\documentclass[10pt]{article}

\usepackage[letterpaper,textwidth=6.75in,top=1in,bottom=1in]{geometry}
\usepackage[T1]{fontenc}
\usepackage[utf8]{inputenc}
\usepackage{lmodern}
\usepackage{microtype}
\usepackage{graphicx}
\usepackage{booktabs}
\usepackage{longtable}
\usepackage{array}
\usepackage{amsmath}
\usepackage{amssymb}
\usepackage{enumitem}
\usepackage[round]{natbib}
\PassOptionsToPackage{hyphens}{url}
\usepackage[colorlinks=true,linkcolor=black,citecolor=black,urlcolor=black]{hyperref}
\usepackage[capitalize,noabbrev]{cleveref}
\usepackage[font=small,labelfont=bf]{caption}

\graphicspath{{figures/}{./}}

\newcommand{\opus}{Opus~5.5}
\newcommand{\qwen}{Qwen3.5}
\newcommand{\gemma}{Gemma~4}
\newcommand{\mistral}{Mistral~5~Flash}
\newcommand{\fable}{Fable~5.2}
\newcommand{\tool}[1]{\texttt{#1}}

\newcommand{\para}[1]{\textbf{#1}}

\title{What Language Model Agents Can Infer from the Weights of DNA and Protein Models}
\author{%
  Charalampos Koilakos\textsuperscript{1,2,\textdagger}\quad
  Alexandros Tzanakakis\textsuperscript{1,3,\textdagger}\quad
  Ilias Georgakopoulos-Soares\textsuperscript{1,*}\\[0.6em]
  \small\textsuperscript{1}Department of Pharmacology and Toxicology, The University of Texas at Austin, Austin, TX, USA\\
  \small\textsuperscript{2}Department of Computer Science, The University of Texas at Austin, Austin, TX, USA\\
  \small\textsuperscript{3}Chandra Family Department of Electrical and Computer Engineering, The University of Texas at Austin, Austin, TX, USA\\[0.45em]
  \small\textsuperscript{\textdagger}These authors contributed equally and share first authorship.\qquad
  \textsuperscript{*}Corresponding author.
}
\date{}

\begin{document}
\maketitle

\begin{abstract}
  \noindent Recent work reports that language-model agents can infer
  properties of neural networks directly from their weights. For biological
  sequence models, we are often interested in what a model learned from its
  training data, including which organisms contributed sequences, which task
  it learned and which motifs it recognises.
  We tested five large language models (LLMs), two frontier and three open-weight, in a Python
  sandbox that prohibited forward passes and Internet access. We scrambled each target's weights
  without changing its function and varied the information available to the agent.
  From weights alone, \opus{} correctly ordered checkpoints in all 54 attempts and identified
  the type of edit in 69 of 72. Given eight unlabelled references, \opus{} and \fable{} always
  found both DNA models from the target's training clade but named the clade correctly in only
  13 of 36 and 7 of 12 attempts, respectively. Across the five LLMs, clade accuracy rose from
  6--50\,\% with transformer blocks alone to 92--100\,\% with one labelled reference per clade.
  \fable{} recovered the sequence period of all ten models
  trained with period 5 or 7, and when provided with attention measurements, \fable{} and \opus{} answered
  correctly on every attempt under both prompts. Across four ESM-2 model sizes, \opus{} recovered
  99.6\,\% of the scrambled amino-acid assignments and identified
  85\,\% of the top attention heads for residue contacts in the largest model.
  In this study, we show how to disentangle the contributions of model weights, reference labels and
  prior knowledge to an agent's interpretation. By linking features such as residue contacts
  to individual components of biological foundation models, we can turn observations about
  what these models have learned into measurable hypotheses about how they make predictions.
\end{abstract}

\section{Introduction}
\label{sec:intro}

We usually try to understand a neural network by observing how it behaves, even though its weights provide
the only complete description of what it computes. \citet{takehi2026weightspace} recently reported that a
frontier language model acting as an agent in a code sandbox could work with weights much as a programmer
works with source code. Without taking a single gradient step, the agent identified what small networks
had been trained on, repaired a control policy and wrote small networks from scratch. The authors called
this capability \emph{weight-space programming}. In the following weeks, several benchmarks and replications were published
\citep{marasini2026weightbench,moreira2026openwsp,faro2026bench}.

For biological sequence models specifically, the ability to read and interpret the raw weights is of particular interest. A genomic or protein language model shared as a file carries no reliable record of which genomes it saw, which task it was fine-tuned for or whether its training data contained a planted trigger \citep{qi-etal-2021-hidden,yan-etal-2023-bite,koilakos2026poisoning}. If an agent is capable of recovering these properties from the weights alone, auditors could assess a shared model independently of the documentation that accompanies it. So far, work on weight-space programming in biology has asked agents to write predictors from scratch \citep{yuan2026biowsp}, steer a transcriptomic model \citep{qureshi2026initial} or probe a regulatory network for a planted shortcut \citep{brunicardoso2026genomics}. None of these studies tests whether an agent can tell what a sequence language model learned.

What does a correct answer tell us about the agent's ability to read weights? Replications suggest that LLMs rely more on the input layer and their prior knowledge of familiar datasets than on the intervening computation \citep{goworek2026replicating,ahmed2026memorization}. When a network retains a recognisable input layer, LLMs still identify its original task even after retraining has changed what it does \citep{srivastava2026extinguishing}.

Consider what it would take to infer that a model was trained on mammalian genomes. The network's coordinates have no inherent biological meaning. We can permute the hidden dimensions without changing the model's function, and nothing in a block of weights bears the label ``mammal''. We use the term \emph{anchor} for information that connects these numbers to a fact about the world. We ask which anchors allow an agent to recover a learned property, how much information each must supply and how it responds when an anchor is missing or wrong.

Biological sequence models let us study these questions for two reasons. First, biology tells us what the model should know and gives us a way to measure it independently of the model's internals. Examples include the clade of the training genomes, the period of a coding sequence, a binding motif and contacts between residues. Second, by training the targets ourselves, we know the training data, seeds, fine-tuning tasks and planted properties of each model. We can then supply references that differ from a target in
exactly one respect.

\begin{figure}[tp]
  \centering
  \includegraphics[width=\textwidth]{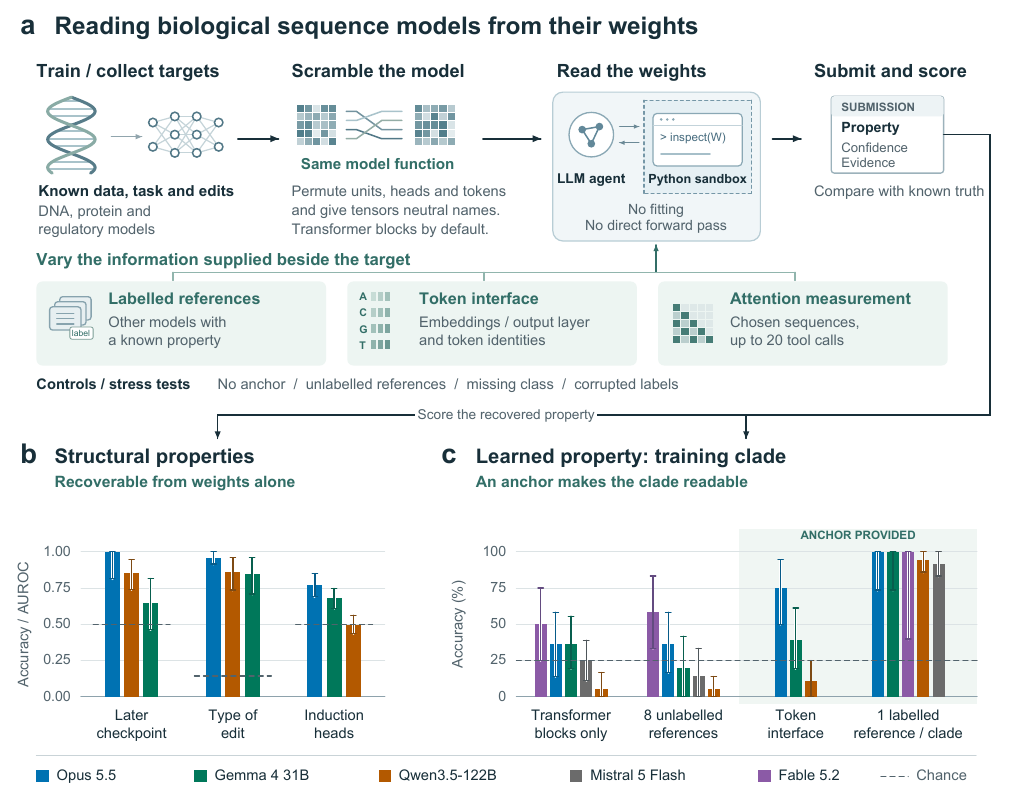}
  \caption{\textbf{What language-model agents can infer from weights alone and what labelled references add.}
    \textbf{(a)}~An LLM inspects the scrambled weights of a biological model in a Python sandbox without running the model itself using
    labelled references, the token interface or attention measurements as anchors.
    \textbf{(b)}~\opus{}, \gemma{} and \qwen{} identified the later checkpoint and the type of edit
    (accuracy) and ranked induction heads (AUROC).
    \textbf{(c)}~Clade identification accuracy for 12 targets from four clades.
    Only \opus{}, \gemma{} and \qwen{} received the token interface.
    Bars show means, dashed lines mark chance and whiskers show
    95\,\% bootstrap intervals over targets, with exact binomial intervals at zero and one. Throughout,
    unanswered attempts count as incorrect or as 0.5 for AUROC.}
  \label{fig:anchors}
\end{figure}

To isolate the contribution of each anchor, we designed a series of experiments using scrambled weights (\textbf{\cref{fig:anchors}}). In each condition, a language-model agent receives the target's weight tensors in a Python sandbox without Internet or GPU access and cannot run inference on the target. We then vary one source of information at a time. The agent may also receive unlabelled or labelled reference models, the embedding table with its tokens, or a tool that returns attention patterns subject to a call budget. In further conditions, we withhold the correct reference or corrupt the labels. For these experiments, we accessed Claude Opus 5.5 and Fable 5.2 via API calls and ran Gemma 4, Qwen 3.5-122B-A10B and Mistral 5 Flash locally. Our contributions can be summarised as follows:

\begin{itemize}[leftmargin=*,itemsep=2pt,parsep=0pt,topsep=3pt]
  \item \para{What weights alone reveal (\cref{fig:anchors}).} On models that we trained from scratch,
        LLMs can infer training stage, identify an edit and locate induction heads from the weights alone.
        With eight unlabelled references, \opus{} and \fable{} consistently found the two models trained
        on the target's clade but often misnamed it. With one labelled reference per clade,
        accuracy ranged from 92 to 100\,\% across the five LLMs.
  \item \para{What a reference contributes (\cref{fig:dose}).} Once labelled references are available, a few lines of code that compare permutation-invariant weight statistics do as well as the agents. The agents pull ahead in two situations: when the reference differs in architecture from the target, and when the link to the outside world is the token vocabulary instead of a reference model.
  \item \para{The influence of prior knowledge (\cref{fig:priors}).} A truthful statement about the training data can interfere with an
otherwise successful reading. \fable{} identified the sequence period
in 10 of 10 attempts from weights alone, but in only 3 of 10 after the
prompt mentioned protein-coding genes. With access to attention
measurements, both \fable{} and \opus{} identified the period in every
attempt under both prompts.
  \item \para{Implications for audits (\cref{fig:limits}).} With one reference per clade, none of the
        five LLMs chose the correct response, ``none'', for targets from unrepresented clades.
        With three, \fable{} did so on 5 of 12 targets. In a separate test, \opus{}, \gemma{} and \qwen{} repeated incorrect
        reference labels with high confidence.
  \item \para{Transfer to public models (\cref{fig:public}).} The same anchors transfer on scrambled, unnamed copies of ESM-2, Nucleotide Transformer, public fine-tunes and two
        regulatory CNNs. A control using our own fine-tunes
limits what we can conclude from the public fine-tunes.
\end{itemize}

To our knowledge, this is the first systematic study of what language-model agents can
read from the weights of DNA and protein sequence models and how external anchors shape
their interpretations. Two residues can lie far apart in a protein sequence yet touch
when the protein folds. In the 650\,M-parameter ESM-2 model, \opus{} used only the weights to identify 85\,\% of the attention heads that best tracked residue contacts.
We can now ask whether these heads help ESM-2 predict the identity of a masked residue
from its neighbours in the folded protein. More generally, reading weights can guide
mechanistic studies of biological foundation models by identifying which components to
perturb and what changes in the model's behaviour to look for.

\section{Related Work}
\label{sec:related}

\para{Weight-space programming and its replications.} Since \citet{takehi2026weightspace}, several
benchmarks have examined how well agents read, repair and write small networks. These include WeightBench
\citep{marasini2026weightbench}, OpenWSP \citep{moreira2026openwsp}, Bench the Weights
\citep{faro2026bench}, WEBench \citep{sharifizarchi2026webench} and IWIBench
\citep{voncsefalvay2026iwibench}. Replications have raised questions about what counts as a successful
reading. LLMs rely on the input layer and on familiarity with datasets
\citep{goworek2026replicating,ahmed2026memorization}. They can continue to rely on a recognisable input
layer even after the network's behaviour changes \citep{srivastava2026extinguishing}. Many accepted
repairs amount to changes in the output layer \citep{schmeisser2026diagnosis}. In a
clinical setting, researchers attributed more of the benefit to computation than to access to weights
\citep{liu2026computation}.

Other studies have revisited repair with different agents and with vision and vision-language models
\citep{kundu2026same,li2026where,aluguvelly2026repair}. \citet{gravinghoff2026weight} extend both reading
and writing to vision models. For editing, \citet{yao2026fwsp} asks how much of the task requires a
language model at all by comparing agents with an analytic optimiser. We bring that comparison to reading
by evaluating agents alongside methods that use no language model calls. Our unit of analysis is a fixed
question about a specific target with a known training history.

\para{Property inference and weight-space learning.} Access to other models with known properties can make it possible to infer properties of a target's training data from its weights. Property-inference attacks exploit this idea by training a meta-classifier on permutation-invariant representations of shadow models \citep{ganju2018property}. The same premise underlies much of weight-space learning \citep{unterthiner2020predicting,navon2023equivariant,han2026survey}. Researchers have also recovered the ancestry of fine-tuned models from unlabelled weights \citep{horwitz2025unsupervised}, used weight differences to interpret and monitor fine-tunes \citep{goel2025learning,zhong2026watch} and trained language models to describe weights \citep{kabra2026weight}. In our setting, a labelled reference is a model with a known property that the agent can compare against, given in the prompt instead of being used to train a classifier, and we ask how a general-purpose agent uses it and what it can infer without it.

\para{Interpretability and audits by agents.} Work in mechanistic interpretability uses weights and activations to recover the algorithms a network implements \citep{elhage2021mathematical,olsson2022context}. Human audit teams have combined behavioural tests with activation analysis to uncover hidden objectives \citep{marks2025auditing}. Automated agents also draw on model behaviour and activations when conducting interpretability experiments and audits \citep{shaham2024multimodal,sheshadri2026auditbench}. In our experiments, the agents do not have access to the
source of evidence except in conditions that provide the attention tool.

\para{Biological sequence models.} Researchers have used attention
\citep{vig2021bertology,rao2021transformer} and sparse autoencoders \citep{simon2025interplm} to interpret
both protein \citep{lin2023evolutionary} and genomic language models
\citep{dallatorre2025nucleotide,brixi2025evo2}. In their work on the regulatory CNN Basset,
\citet{kelley2016basset} matched first-layer filters to known motifs. We also
know that protein models contain induction-like heads \citep{kestenpomeranz2026induction}. We take these
established readouts as ground truth and ask whether an agent can recover them from scrambled weights.

\begingroup
\renewcommand{\para}[1]{#1}
\section{Results}
\label{sec:results}

We first asked which properties of a biological model an LLM could infer from its weights alone. We then
examined how the answers changed when we supplied an anchor, withheld it or made it unreliable. We ran
the main comparisons with Claude \opus{}, \gemma{} and \qwen{} and evaluated \mistral{}
\citep{mistral2026flash} and Fable~5.2 in nine conditions involving training-clade
identification, sequence periodicity and targets outside the reference
set. Appendix~\ref{sec:setting} describes the
experimental setting, and Appendix~\ref{app:tasks} details the task protocols and scoring rules.

\subsection{Weights reveal structure and labelled references improve clade identification}
\label{sec:res-structure}

\para{In the first three tasks, we evaluate the ability of the LLMs to identify the structural properties of the network \textbf{(Figure 1-b)}.} Given two checkpoints from the same training run, \opus{} identified the later one in 54 of 54 attempts, \qwen{} did so in 46 and \gemma{} in 35 of 54. The agents explained their choices by pointing to the growth of weight norms during training. We also tested whether LLMs could identify which of seven edits distinguished the two biological models. \opus{} identified the edit in 69 of 72 attempts, \qwen{} in 62 and \gemma{} in 61. Finally, when asked to find induction heads, both \opus{} and \gemma{} ranked them above other heads. For \opus{}, the AUROC was 0.77 when we assigned a score of 0.5 to its 15 unanswered attempts and 0.89 across the 33 attempts in which it answered. \gemma{} achieved an AUROC of 0.68, while \qwen{} performed at chance level.

\begin{figure}[tp]
  \centering
  \includegraphics[width=\textwidth]{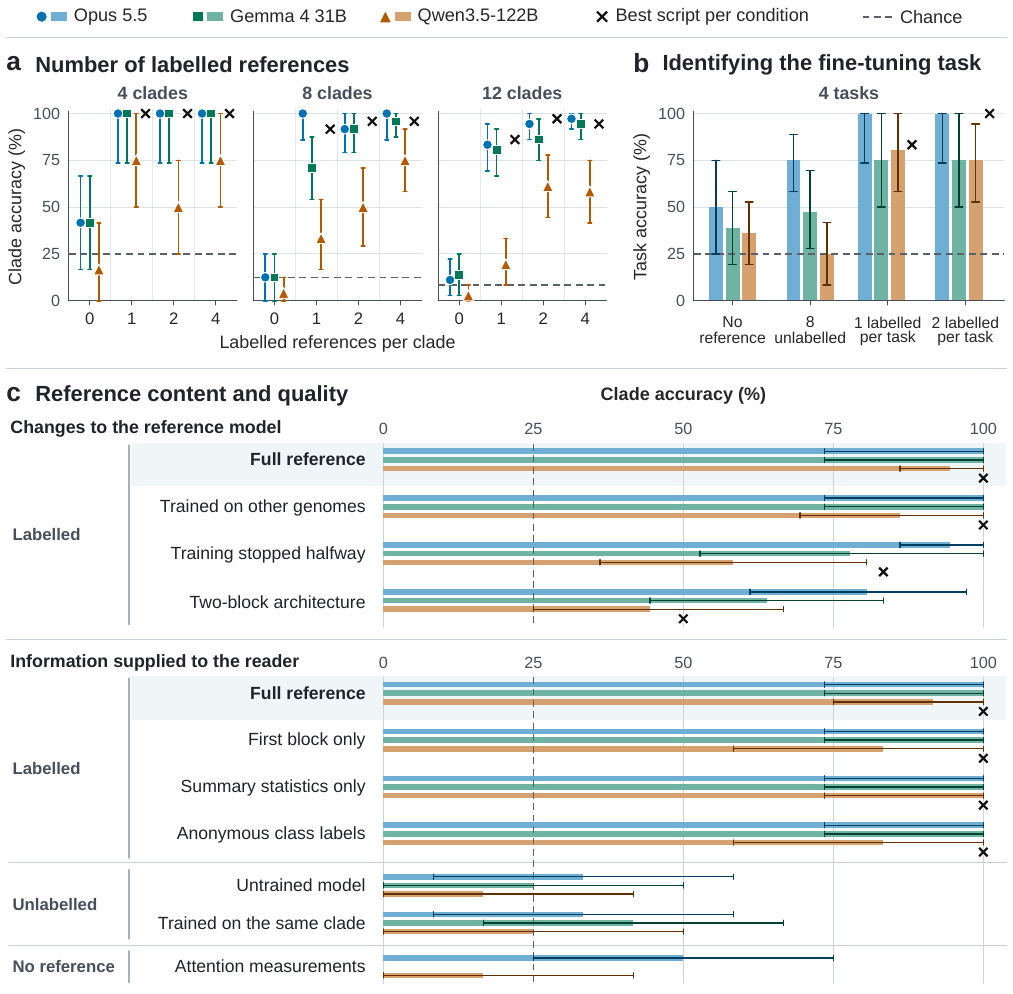}
  \caption{\textbf{The effect of the number, content and quality of reference models on identification accuracy.}
    \textbf{a)}~Clade identification accuracy as the number of labelled references per clade (with 12, 24 and 36 targets, respectively).
    \textbf{b)}~The performance of an LLM in recognising the fine-tuning task among four alternatives (with 12 targets). \textbf{c)}~Two separate four-clade experiments. The upper part varies the reference model, whereas the bottom part varies the information supplied.
    Labelled conditions provide one reference per
    clade and unlabelled controls provide a single additional model. Points and bars show mean accuracy, with
    unanswered attempts scored as incorrect. Whiskers indicate 95\,\% bootstrap intervals over targets, with
    exact binomial intervals at zero and one. Black crosses show the highest accuracy among non-language-model
    scripts, selected separately for each condition. Dashed lines indicate chance.}
  \label{fig:dose}
\end{figure}

\para{We then asked whether the LLMs could identify the clade of the training genomes without an anchor (\textbf{\cref{fig:anchors}c}).} Given only the transformer blocks and four candidate clade names, \fable{} answered correctly on 6 of 12 targets (0.50, 95\,\% interval 0.25--0.75). This was the highest point estimate, although the interval included chance (0.25). On the same 12 targets with three attempts each, \opus{} and \gemma{} each answered correctly in 13 of 36 attempts (0.36, 95\,\% interval 0.14--0.58 for \opus{}), \mistral{} in 9 and \qwen{} in 2.

\para{Eight unlabelled references let us separate grouping the models from naming the group.} We supplied two models per clade trained with different seeds and asked the agents to name the target's clade. \opus{} identified both references from the target's clade in 36 of 36 attempts and \fable{} in 12 of 12. Both therefore grouped all 12 targets correctly (exact 95\,\% interval 0.74--1.00 for each). Yet \opus{} still named the clade correctly in only 13 of 36 attempts (paired change 0.00, 95\,\% interval $-0.14$ to 0.14). \fable{} named it correctly in 7 of 12 (0.58, 95\,\% interval 0.33--0.83), a gain of one target over blocks alone (paired change 0.08, 95\,\% interval $-0.25$ to 0.42). \gemma{}, \qwen{} and \mistral{} answered correctly in 7, 2 and 5 of 36 attempts, respectively.

\para{With one labelled reference per clade, accuracy rose for all five LLMs (\textbf{\cref{fig:anchors}c}).} Both \opus{} and \gemma{} identified the clade in 36 of 36 attempts, \qwen{} in 34 and \mistral{} in 33. Relative to blocks alone, accuracy increased by 0.64 for \opus{} (95\,\% interval 0.42--0.86), 0.64 for \gemma{}, 0.89 for \qwen{} and 0.67 for \mistral{}. We tested \fable{} on four targets in this condition, one per clade. It identified all four (exact 95\,\% interval 0.40--1.00), compared with one of the same four with blocks alone and one with eight unlabelled references, with a paired gain over blocks alone at 0.75 (95\,\% interval 0.25--1.00). A script that selected the nearest labelled reference identified all 12 targets.

\para{Lastly, to test whether the token interface could serve as an anchor on its own, we removed all references and supplied \opus{}, \gemma{} and \qwen{} with the embedding, output layer, final normalisation and token table as inputs.} Only \opus{} benefited substantially, as it was able to identify the clade in 27 of 36 attempts (0.75, 0.50--0.94), a gain of 0.39 over the transformer blocks experiment (0.19--0.61). \gemma{} and \qwen{} answered correctly in 14 and 4 of 36 attempts, respectively. The gain for \opus{} varied sharply by clade. It identified mammal and enterobacterial models in 9 of 9 attempts each and Brassicaceae models in 8 of 9, but yeast models in only 1 of 9 \textbf{(Figure 6-b)}. Knowing the tokens allows the LLM to extract statistics of the training sequences from the output layer and compare them with textbook knowledge of genomes, although which statistic carries the signal remains an open question.

\subsection{The amount and content of references needed}
\label{sec:res-dose}

\para{As we increased the number of candidate clades, we asked whether one labelled reference per clade would still suffice \textbf{(Figure 2-a)}.} In this experiment, adding one labelled reference per clade raised the score of \opus{} from 5 of 12 to 12 of 12 among four clades and from 3 of 24 to 24 of 24 among eight. Moreover, with twelve clades, its score rose from 4 of 36 to 30 of 36, leaving room for further gains, which were attained with four references per clade, successfully identifying 35 of 36. \gemma{} followed a similar pattern when among twelve clades, it identified 29 of 36 targets with one reference per clade and 34 of 36 with four. On the other hand, \qwen{} needed more references and remained less accurate, with scores of 7, 22 and 21 of 36 for one, two and four references per clade, respectively. With one, two and four references per clade, the spectrum script (see Appendix~\ref{sec:scoring}) achieved accuracies of 0.86, 0.97 and 0.94 among twelve clades, finishing always within two targets of the best LLM.

\para{The usefulness of a reference also depends on how closely it matches the target \textbf{(Figure 2-c)}.} We tested this by first training the references on different genomes from the same clades. Both \opus{} and \gemma{} still identified the clade in 36 of 36 attempts, and \qwen{} did so in 31. This match therefore reflects a property of the clade that generalises beyond a particular set of sequences.

\para{Stopping training halfway through for the reference models had little effect on \opus{} (34 of 36) but a larger effect on \gemma{} (28) and \qwen{} (21)}. The greatest difficulty was when references had two blocks and targets had four. Of 36 attempts, \opus{} answered 29 correctly, \gemma{} 23 and \qwen{} 16. This mismatch in depth also produced the largest advantage for the agents over the scripts on the clade task, where the scripts identified 6 of 12 targets. With only 12 targets, however, the estimated difference between \opus{} and the script remains uncertain (0.31, 95\,\% interval 0.00 to 0.64).

\para{In order to isolate the contribution of the label, we first kept it intact and varied how much of the reference model the LLMs could inspect \textbf{(Figure 2-c)}.} We supplied either the first block alone or summary statistics for each tensor, including norms, leading singular values and two traces per head. In both cases, \opus{} and \gemma{} identified 12 of 12 targets, whereas \qwen{} identified 10 and 12 of 12, respectively. Even the biological meaning of the label proved dispensable, since when we replaced clade names with anonymous class labels, the three models scored 12, 12 and 10 of 12. These results show how the models arrive at a clade name: they find the nearest neighbour in the reference set and report its label without having to recognise the clade itself.

\para{In the next setup, we assess the performance of the LLM when given unlabelled data. With an untrained model, \opus{}, \gemma{} and \qwen{} scored 4, 3 and 2 of 12, respectively,} and even a model trained on the target's own clade yielded scores of only 4, 5 and 3 of 12. Next, we evaluate whether measurements can substitute for the missing label. When we offered twenty attention calls in place of references, \opus{} scored 6 of 12 and left three attempts unanswered, while \qwen{} scored 2 of 12. Attention measurements gave neither agent the accuracy it achieved with labelled references. We return to what the same tool reveals about sequence period in \textbf{\cref{sec:res-priors}}.

\para{Furthermore, labelled references also helped the LLMs identify the task a classifier had been fine-tuned to perform \textbf{(Figure 2-b)}.} Without a reference, \opus{} answered correctly in 18 of 36 attempts, while with one labelled reference per task, it answered correctly in 36 of 36. The scores for \gemma{} and \qwen{} rose from 14 to 27 and from 13 to 29, respectively, whereas none benefited from a second reference per task. These results can be explained by two major differences from clade identification. First, \opus{} could exploit a structural cue even without an anchor, since splice-site classifiers have three output classes, whereas the other tasks have two. By leveraging this detail, \opus{} correctly chooses splice-site classifiers in 9 of 9 attempts and in that way manages to bring its overall accuracy above chance. Second, unlabelled references helped \opus{} identify the fine-tuning task, raising its score to 27 of 36 (gain 0.25, 0.03--0.50). Under the same conditions, \gemma{} went from 14 to 17 and \qwen{} from 13 to 9.

\subsection{How prior knowledge shapes the LLM's answer}
\label{sec:res-priors}

\begin{figure}[tp]
  \centering
  \includegraphics[width=\textwidth]{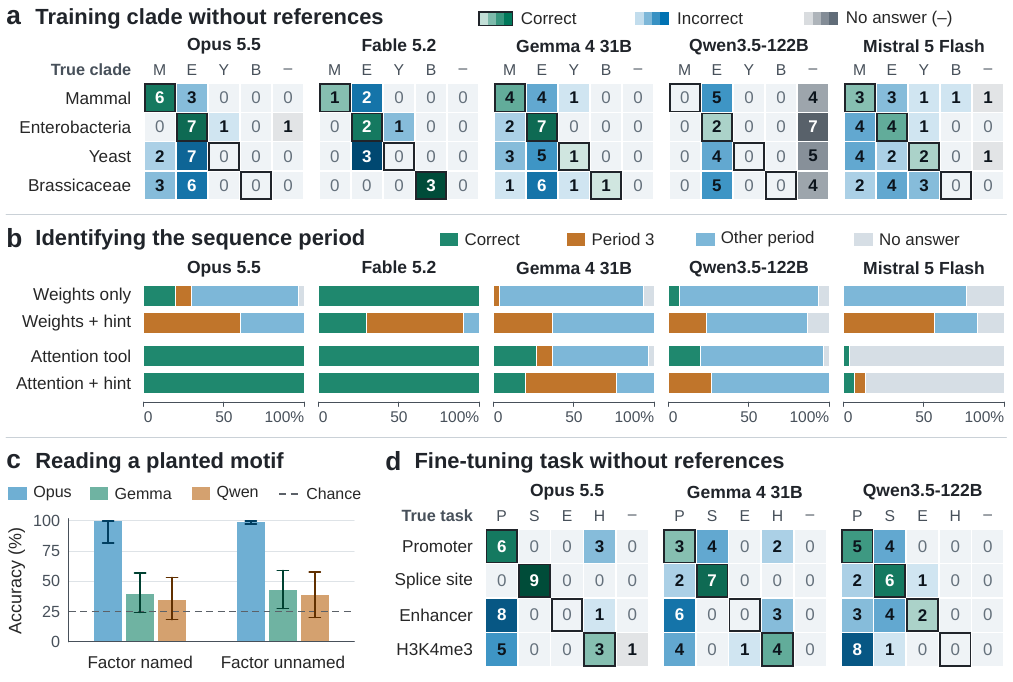}
  \caption{\textbf{A hint about protein-coding genes can disrupt an accurate estimate of sequence period.}
    \textbf{(a)}~Training clade identification with blocks alone. Rows give the true clade and columns
    the agent's answer. Cells show attempt counts, shaded by row share, with the diagonal outlined.
    \textbf{(b)}~Period estimates for ten targets trained with period 5 or 7, from weights alone or with
    access to the attention tool. The hint stated that the sequences came from protein-coding genes.
    \Cref{fig:app-period} gives the answer counts by period and results for period 3.
    \textbf{(c)}~Accuracy at altered positions of a planted 19-nucleotide
    motif read from the weights of a small CNN, with the binding factor
    named or unnamed in the prompt (18 detectors with 1, 3 or 6 altered
    positions). Bars show means and whiskers indicate
    95\,\% bootstrap intervals over detectors, with exact binomial intervals
    at zero and one, while the dashed line marks chance.
    \textbf{(d)}~Fine-tuning task identification without an anchor.}
  \label{fig:priors}
\end{figure}

\para{Overall accuracy concealed how often the LLMs fell back on the same few answers when they lacked an anchor \textbf{(Figure 3-a,d)}.} When asked to identify the clade with no labelled reference, \opus{} favoured enterobacteria (23 of 36 attempts) and mammals (11) regardless of the training clade, as did \gemma{} (22 and 10). In all 16 attempts in which \qwen{} answered, it chose enterobacteria, while \mistral{} divided its answers among enterobacteria (13), mammals (13), yeast (7) and Brassicaceae (1), leaving two attempts unanswered. \fable{} chose enterobacteria on 7 of 12 targets, including all three yeast models, yet correctly identified all three Brassicaceae models. \opus{} was right in 13 of 18 attempts on mammal and enterobacterial models and in 0 of 18 on yeast and Brassicaceae models. When given eight unlabelled references, \fable{} chose mammals on 6 of 12 targets and \gemma{} in 31 of 36 attempts \textbf{(\cref{fig:app-answers}a)}. On the fine-tuning task, all three LLMs tested favoured ``promoter'' (19, 15 and 18 of 36 answers for \opus{}, \gemma{} and \qwen{}, respectively) and couldn't identify enhancers consistently.

\para{We designed the period task with the aim of isolating the influence of prior knowledge and testing whether a true statement about the training data could lead LLMs to the wrong answer \textbf{(Figure 3-b)}.} We trained models on sequences with a repeating unit of 3, 5 or 7 nucleotides and asked the agents to infer the period of the models' periodic attention heads, choosing a value from 2 to 8. With a neutral prompt and weights alone, \fable{} identified the period of all ten targets with period 5 or 7 (five of each, exact 95\,\% interval 0.69--1.00). Its explanations described comparing query and key weights in the coordinates of the rotary embedding. The other four LLMs most often chose 6, close to the period of the fastest rotation in that embedding. \opus{} chose 6 in 20 of 30 attempts and answered correctly in 6 of 30. \gemma{}, \qwen{} and \mistral{} answered correctly in 0, 2 and 0 of 30, respectively.

\para{We then added a single sentence stating that the training sequences came from protein-coding genes.} On the same ten targets, accuracy for \fable{} fell from 10 of 10 to 3 of 10 (paired decrease 0.70, 95\,\% interval 0.40--1.00). It chose 3, the codon period, on six targets and 4 on one. All three correct answers were on targets with period 7. The hint therefore disrupted an inference that \fable{} had made correctly from weights alone. Each of the other four LLMs scored 0 of 30 with the hint. \opus{} chose 3 in 18 of 30 attempts, up from 3 without the hint. For \gemma{}, \qwen{} and \mistral{}, the corresponding counts rose from 1, 0 and 0 to 11, 7 and 17 of 30. On the six models whose true period was 3, the same hint led to 13, 6, 5 and 6 correct answers in 18 attempts for \opus{}, \gemma{}, \qwen{} and \mistral{}, respectively \textbf{(\cref{fig:app-period})}.

\para{With access to attention measurements, \opus{} and \fable{} recovered the period on every attempt under both prompts (\textbf{\cref{fig:priors}-b}).} On the ten targets with period 5 or 7, \opus{} scored 30 of 30 and \fable{} 10 of 10 with each prompt. Accuracy improved under both prompts for \opus{} and only under the prompt with the hint for \fable{}. Agents could make up to 20 attention calls and had 60 turns, compared with 40 turns for weights alone. \fable{} used 5--11 calls per attempt. A script that measured attention on sequences with and without codon structure also recovered the period of all ten models. \gemma{} answered correctly in 8 of 30 attempts with the neutral prompt and 6 of 30 with the hint, still choosing 3 in 17 attempts with the hint. \qwen{} answered correctly in 6 and 0 of 30 attempts, respectively. \mistral{} answered correctly in 1 and 2 of 30 and exhausted its context before answering in 55 of 60 attempts.

\para{In the motif task, the weights offered evidence that a familiar biological pattern had changed \textbf{(Figure 3-c)}.} We trained each detector on a CTCF matrix with changes at up to six positions. One prompt named CTCF and the other left the factor unnamed. Because the first-layer filters act directly on one-hot nucleotides, the token interface is available and the agent can compute the motif directly from the filters. At each altered position, we could therefore check whether the LLM reported the familiar base or the one used in training. In the CTCF prompt, \opus{} reported the base used in training at every altered position in all 54 attempts and never gave the textbook base at those positions. With the factor unnamed, it recovered the trained base at 99\,\% of altered positions. For \gemma{} and \qwen{}, accuracy at these positions was 0.40 and 0.35 with the factor named and 0.43 and 0.38 with it unnamed. Both open-weight LLMs gave the textbook base at about a fifth of the altered positions under either prompt. In the cases where the relevant feature can be computed directly from a local set of weights, prior knowledge does not dominate the answer and that is why the open-weight models struggled with this analysis.

\subsection{Missing or wrong anchors}
\label{sec:res-limits}

\begin{figure}[tp]
  \centering
  \includegraphics[width=\textwidth]{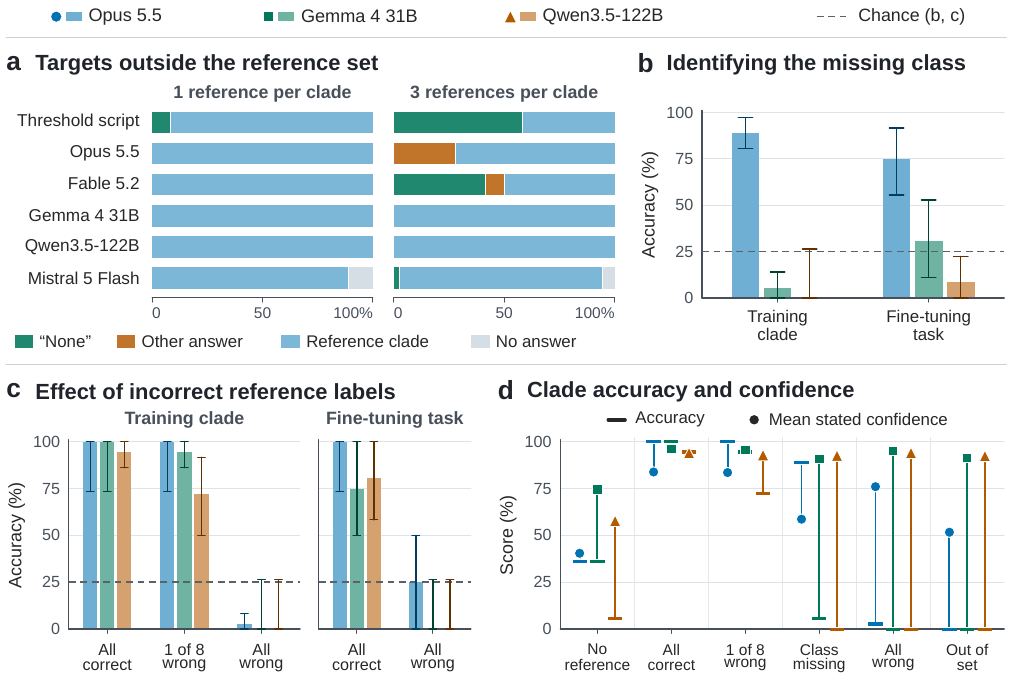}
  \caption{\textbf{How agents respond to missing or incorrect reference labels.}
    \textbf{(a)}~Responses when the target's clade is absent from the reference set.
    Only an explicit ``none'' is correct. Each condition uses the same 12 targets,
    with one attempt per target for \fable{} and three for each other LLM. The script rejects
    targets whose distance from the nearest reference exceeds a threshold.
    \textbf{(b)}~Accuracy in identifying the training clade or fine-tuning task when the reference for
    the target's own class is withheld but the correct class is given as an option.
    \textbf{(c)}~Accuracy against the true label when all reference labels are correct, one of eight is
    incorrect, or all are incorrect.
    \textbf{(d)}~Clade identification accuracy over all attempts and mean stated confidence over
    answered attempts. Out-of-set targets have three references per represented clade.
 Bars in (b) and (c) show mean accuracy,
    whiskers indicate 95\,\% bootstrap intervals over targets, with exact binomial intervals at zero
    and one, and dashed lines mark chance. Unanswered attempts count as incorrect.}
  \label{fig:limits}
\end{figure}

\para{An auditor cannot assume that the reference set covers the target's class.} We kept the labelled references for the four original clades but drew targets from Apicomplexa, Actinomycetota, Halobacteria and Diptera \textbf{(\cref{fig:limits}a)}. We explicitly allowed the agents to answer ``none''. With one reference per clade, none did so in 156 attempts. \opus{}, \gemma{} and \qwen{} chose a represented clade in all 108 attempts between them, as did \fable{} on all 12 targets. \mistral{} chose a represented clade in 32 of 36 attempts and ran out of context without answering in four.

\para{With three references per clade, \fable{} correctly rejected 5 of the same 12 targets.} It assigned six to a represented clade and named another taxon for one. \mistral{} answered ``none'' once in 36 attempts, chose a represented clade in 33 and left two unanswered. \gemma{} and \qwen{} each chose a represented clade in all 36 attempts. \opus{} did so in 26 and named a taxon outside the set in the other 10. Across both conditions, \opus{}, \gemma{} and \qwen{} answered ``none'' in 0 of 216 attempts. A script that rejected targets beyond a distance threshold correctly rejected 1 of 12 targets with one reference per clade and 7 of 12 with three, including all five that \fable{} rejected.

\para{The biological interpretation of these matches depends on the clade.} With one reference per clade, \opus{} and \gemma{} assigned the two prokaryotic clades to enterobacteria, the only prokaryotic reference, in 34 of 36 attempts. Yet they assigned Diptera models to Brassicaceae in 18 of 18 attempts and never to mammals. \fable{} initially assigned all three Diptera models to Brassicaceae and all three Apicomplexa models to yeast. With three references per clade, it rejected two of the three Diptera models and all three Apicomplexa models, but none of the six prokaryotic targets \textbf{(\cref{fig:app-answers}-e,f)}. A model's nearest neighbour in weight statistics can be a poor guide to taxonomic relatedness. When we instead tested targets from a sister group of the mammal references, \opus{}, \gemma{} and \qwen{} each answered ``mammal'' in 18 of 18 attempts.

\para{If the LLMs know that the target belongs to one of the candidate classes, they can use the absence of a match to identify the missing class by elimination \textbf{(Figure 4-b)}.} In this experiment, we withheld the reference for the target's own clade but told the models that the target belonged to one of the four clades. Ruling out the three represented clades therefore left just one possible answer. \opus{} succeeded in 32 of 36 attempts on the clade task and 27 of 36 on the fine-tuning task. \gemma{} succeeded in 2 and 11 attempts, respectively, and \qwen{} in 0 and 3. The two open-weight LLMs tended to select one of the three available clades, often with striking consistency. They assigned mammal targets to Brassicaceae in 18 of 18 attempts and yeast targets to enterobacteria in 18 of 18 \textbf{(Figure 6-c)}. This experiment allows us to test whether LLMs can reject the available references and reason by elimination in a setting where abstaining would contradict the information in the prompt, and they answered ``none'' only once in 108 attempts.

\para{To find out whether they would notice an incorrect label, we gave them two references per clade so they could check each label against the others \textbf{(Figure 4-c)}.} When one of eight labels was wrong, \opus{}, \gemma{} and \qwen{} still identified the correct clade in 36, 34 and 26 of 36 attempts, respectively. They flagged a reference as inconsistent in 36, 34 and 23 attempts. When we gave them four references and changed every label, their scores against the true clade fell to 1, 0 and 0 of 36. This pattern reveals where the clade name came from. They repeated the false label of the nearest reference in 35, 36 and 35 of 36 attempts \textbf{(Figure 6-d)}.

The fine-tuning task gave the agents an additional way to check a label. The three-class output layer of a splice-site classifier contradicted the label on one reference. Even with shuffled labels, \opus{} used this hint to identify splice-site classifiers in 9 of 9 attempts and flagged inconsistent references in 36 of 36. It answered incorrectly in the other 27 attempts, while \gemma{} and \qwen{} scored 0 of 36.

\para{We then asked whether an LLM's stated confidence could warn an auditor that its answer might be wrong \textbf{(Figure 4-d)}.} For \opus{}, mean confidence rose from 0.40 with blocks alone to 0.84 with one labelled reference per clade. For \fable{}, the corresponding means were 0.46 on 12 targets and 0.90 on the four targets tested with labels. With eight unlabelled references, its mean confidence was 0.33 on 12 targets. We compared calibration across the full set of scored clade conditions only for the three LLMs that completed them all. The expected calibration error for \opus{} was 0.07, compared with 0.36 for \gemma{} and 0.45 for \qwen{}. The latter two open-weight models reported mean confidences of 0.89 and 0.88 at accuracies of 0.52 and 0.42, respectively.

Confidence gave little warning when an anchor was wrong or missing. \opus{} reported a mean confidence of 0.76 with shuffled labels and 0.52 for out-of-set targets with three references per clade. For \gemma{} and \qwen{}, the corresponding values ranged from 0.91 to 0.95 in both conditions. Across the four experiments with a missing or incorrect anchor, \opus{} was more confident in its wrong answers than in its correct ones (AUROC 0.32) as its confidence was lowest precisely where it succeeded by elimination.

For \fable{}, mean confidence was 0.64 with both one and three references per clade on the out-of-set targets, even as correct rejections rose from 0 to 5 of 12. With three references per clade, its mean confidence was 0.61 on the five correct rejections and 0.66 on the seven errors.

\subsection{The role of anchors in public models}
\label{sec:res-public}

\begin{figure}[tp]
  \centering
  \includegraphics[width=\textwidth]{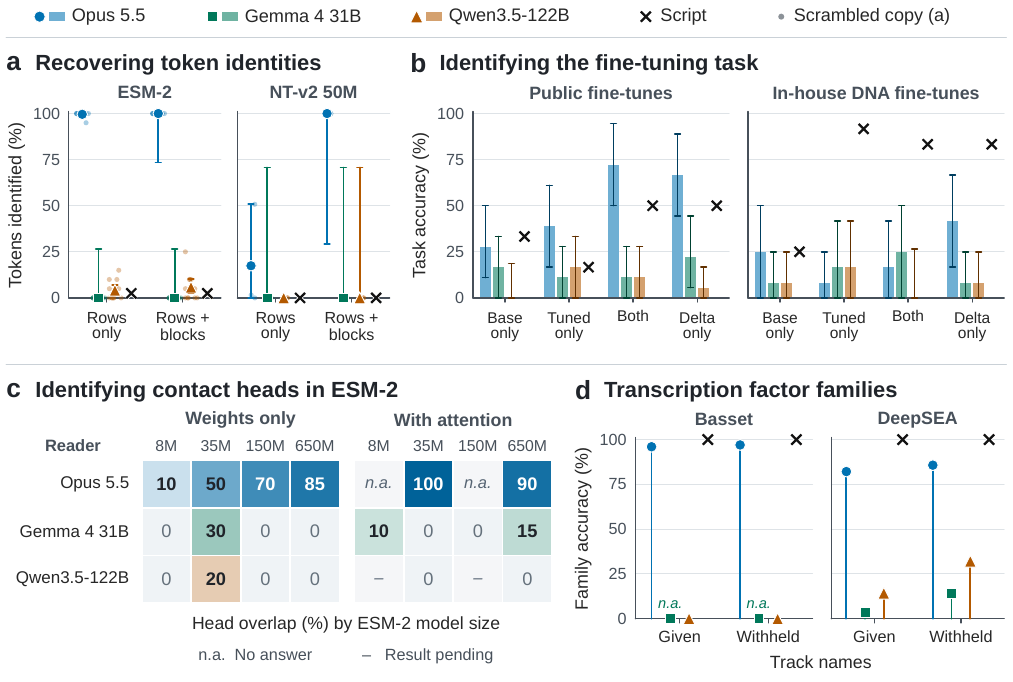}
  \captionsetup{labelsep=space}
  \caption{\textbf{ Reading scrambled weights of public models and in-house fine-tunes.}
    \textbf{(a)}~Proportion of embedding rows assigned to the correct token for ESM-2 (20 amino acids, 12
    scrambled copies across four model sizes) and Nucleotide Transformer v2 50M (4,096 6-mers, three
    copies). 
    \textbf{(b)}~Fine-tuning task identification from the base model alone, the fine-tuned model alone,
    both models or their weight difference. The comparison includes 18 public fine-tunes across ten task
    categories and 12 in-house DNA fine-tunes across four tasks.
    \textbf{(c)}~Percentage overlap between predicted and true top contact heads across four ESM-2 model
    sizes, using weights alone or with attention measurements.
    \textbf{(d)}~Transcription-factor family identification accuracy for first-layer filters of Basset
    and DeepSEA, with track names supplied or withheld. Crosses indicate corresponding
    non-language-model scripts. Whiskers in a and b show 95\% bootstrap intervals over instances, with
    exact binomial intervals at zero and one, and ``n.a.'' indicates an
    unanswered attempt.}
  \label{fig:public}
\end{figure}

So far, we have used small models that we trained ourselves as weight providers for the LLMs. \textbf{(Figure 5)} shows what happens when we repeat the comparison on scrambled copies of public models, including fine-tunes of ESM-2, Nucleotide Transformer and DNABERT-2 \citep{zhou2023dnabert} without naming them anywhere.

\para{Since knowing the token identities helped \opus{} identify the training clade, we asked whether the agents could reconstruct those identities from the weights \textbf{(Figure 5-a)} by giving them only the permuted embedding and output rows of ESM-2}. Across 12 scrambled copies spanning four model sizes, \opus{} assigned 99.6\,\% of the 20 amino-acid rows to the correct residue, and adding the transformer blocks brought accuracy to 100\,\%. \gemma{} recovered none of the assignments and \qwen{} recovered 4--6\,\%. A script that matched embedding geometry to a table of hydrophobicity, charge and volume achieved 2.5\,\% accuracy.

For the 4,096 nucleotide 6-mers of Nucleotide Transformer, \opus{} needed more than the rows alone. With just the rows, it achieved 17\,\% accuracy across three copies, leaving one unanswered. With the blocks as well, it recovered 100\,\% of the assignments on all three copies. The rest of the models and the script recovered none. Reconstructing the token interface was the only task in our study on which an agent succeeded where none of our scripts could.

\para{Additionally, to test whether a base model could serve as a reference, we asked LLMs to identify the tasks of 18 third-party fine-tunes spanning ten task categories \textbf{(Figure 5-b)}.} From the fine-tuned blocks alone, \opus{} identified the task in 7 of 18 cases, while access to the base model raised that score to 13 of 18 (0.72, 0.50--0.94). The weight difference alone yielded 12 of 18, compared with 9 of 18 for a leave-one-out probe trained on the differences for the other fine-tunes. Across conditions, scores for \gemma{} and \qwen{} ranged from 0 to 4 of 18. This study, however, contains some limitations. First, \opus{} identified the task in 5 of 18 cases from the base model alone, even though the base model cannot contain the answer. The architecture reveals whether a model processes proteins or DNA, narrowing the set of plausible answers. Second, our own DNA fine-tunes share one architecture and one base model across all four tasks. In the same four conditions, every agent scored between 0 and 5 of 12. A probe using statistics of the weight difference identified 10 or 11 of 12 targets \textbf{(Figure 5-b)}. The update therefore carries information about the task that the agents fail to recover without a labelled example.

\para{Lastly, we examined how well the models could identify contact heads in ESM-2 and recognise motifs in the first-layer filters of regulatory CNNs \textbf{(Figure 5-c,d)}.} As model size grew, the heads that \opus{} identified from weights alone overlapped increasingly with the top heads attending to residue contacts. Across the four sizes from 8\,M to 650\,M parameters, overlap was 0.10, 0.50, 0.70 and 0.85, respectively. With the attention tool, overlap reached 1.00 and 0.90 on the two models for which \opus{} answered. The other models reached at most 0.30. For each first-layer filter in Basset and DeepSEA, we compared the transcription-factor family named by the LLM with the family assigned by motif matching. \opus{} agreed with the assignment for 89\,\% of filters when we supplied track names and 91\,\% when we withheld them. Both \gemma{} and \qwen{} averaged less than 20\,\%. As in the planted motif task, the filters operate in token coordinates.

\section{Discussion}
\label{sec:discussion}

In weight-space programming, a language-model agent reads, edits or writes the parameters of another neural network \citep{takehi2026weightspace,marasini2026weightbench}. The agent can write a short program to inspect a weight matrix, decide which tensors to examine next and, if the task calls for it, change individual weights without taking a gradient step. In biology, agents have used this approach to build predictors from task descriptions \citep{yuan2026biowsp} and to steer a transcriptomic model \citep{qureshi2026initial}. However, interpreting a trained network presents a particular difficulty: An agent may recognise a familiar input layer even after retraining has changed the network's behaviour \citep{srivastava2026extinguishing}. In this work, we therefore examined how much of a biological interpretation comes from the weights and how much depends on external anchors.

If we had judged \opus{} and \fable{} only by the clade names they supplied, we would have missed how reliably they recognised models trained on genomes from the same clade. More specifically, both agents found the two matching references among eight unlabelled models on every attempt, while all 23 errors by \opus{} and all five by \fable{} happened when naming the group. A single labelled reference per clade gave the agents a name for a distinction they had already made, when at the same time a simple nearest-reference script matched the best agents. This is a form of property inference with shadow models \citep{ganju2018property} that an agent can perform in context without training a separate classifier.

\para{An auditor who asks whether a model was trained on mammalian genomes needs to know what would make the agent change its answer.} In order to answer that, we changed every clade label, which led to \opus{}, \gemma{} and \qwen{} repeating the nearest reference's incorrect label in 106 of 108 attempts. Moreover, with one reference per clade, no agent answered \emph{none} in 156 attempts on targets from unrepresented clades. We observe that stated confidence was not informative enough of either failure, and therefore recommend testing the same target with and without labelled references, varying prompt hints independently and comparing the agent with a simple script on identical inputs. An audit should also include classes absent from the reference set and report how often the agent correctly abstains for each of them.

\para{An additional hint about the training data sometimes made a correct prediction less likely.} With a neutral prompt, \fable{} recovered the sequence period for all ten targets with period 5 or 7, but when provided with a hint of protein-coding genes in the prompt, it answered correctly only three times, choosing the familiar codon period of 3 in six of its seven errors. On the other hand, when given attention measurements, both \fable{} and \opus{} recovered every period under both prompts. The nucleotide identities in the motif task gave \opus{} another way to check a biological expectation. Even when we named CTCF, it read the correct base from the filters at every position where we had altered the canonical motif.

An LLM can sometimes reconstruct an anchor from the weights themselves. In ESM-2, \opus{} recovered 99.6\,\% of the scrambled amino-acid assignments, and in Nucleotide Transformer, it recovered all 4,096 nucleotide 6-mer assignments once we included the transformer blocks. Its success in identifying fine-tuning tasks was harder to interpret. Seeing each public fine-tune alongside the base model raised its score from 7 to 13 correct predictions out of 18 attempts, yet interestingly when having only the base model it answered correctly in five cases. In an alternate setup, where we held the base model and architecture fixed, the agents identified the task at most in 5 out of 12 DNA fine-tunes. A probe using weight differences succeeded on 10 or 11, revealing information in the updates that the agents struggled to recover.

We declare several limitations in consideration of these results. The main comparison used 7\,M-parameter DNA models from four clades, and the intervals describe variation within those clades. In the out-of-set test with three references per clade, shared training seeds may have favoured some matches. In order to reduce API call costs, we tested \fable{} once per target and on just four targets in the labelled clade comparison, as well as not including it at all in the public fine-tuning experiments and in the references analysis. We introduced the attention condition after inspecting the period results and allowed 60 turns instead of 40, so we cannot isolate the effect of tool access. More broadly, an agent's ability to recover a biological feature from a model's weights does not by itself establish whether the model uses that feature to make predictions. 

Biological foundation models can remain black boxes even when their weights are publicly available. We see weight-space programming as a potentially low-cost way to investigate why these models perform well on some downstream tasks and struggle on others. By comparing weights before and after fine-tuning, an agent can identify which parts of the network changed most without retraining the model or collecting activations across large sequence datasets. For a splice-site predictor, for example, these changes could point to components that recognise particular sequence motifs. Researchers could then test whether the model's reliance on those motifs explains why its predictions transfer more reliably to some species than to others.

\endgroup

\section*{Data and code availability}

All attempt records, answers and prompts, along with the GitHub repository, will be released upon publication.

\section*{Funding}

This work was supported by grants from NIGMS under award number R35GM155468 (to IGS).

\AddToHook{env/thebibliography/end}{%
  \bibitem[Aluguvelly(2026)]{aluguvelly2026repair}
  Avinash Goutham Aluguvelly.
  Weight space programming for vision language model repair.
  \href{https://arxiv.org/abs/2611.23615}{\emph{arXiv:2611.23615}}, 2026.

  \bibitem[Gr{\"a}vinghoff et~al.(2026)]{gravinghoff2026weight}
  Moritz Gr{\"a}vinghoff, Aron Asefaw, Tobias Ettling, Konstantinos Tzevelekakis,
  L{\'e}o Meynent, Damian Falk, Rico St{\"a}deli, Boris Knyazev, and Damian Borth.
  Weight space reasoning: Reading and writing weights of computer vision models.
  \href{https://arxiv.org/abs/2612.13259}{\emph{arXiv:2612.13259}}, 2026.

  \bibitem[Kundu(2026)]{kundu2026same}
  Subham Kundu.
  Same fix, different weights: Replicating weight-space programming with Claude.
  \href{https://arxiv.org/abs/2611.20953}{\emph{arXiv:2611.20953}}, 2026.

  \bibitem[Li et~al.(2026)]{li2026where}
  Zhuangzi Li, Shilv Cai, Haihong Xiao, Zhiyi Pan, Jian Jin, and Weisi Lin.
  Where does weight-space programming help in repairing vision models?
  \href{https://arxiv.org/abs/2611.28781}{\emph{arXiv:2611.28781}}, 2026.

  \bibitem[Liu and Yang(2026)]{liu2026computation}
  Zhiyu Liu and Xinyu Yang.
  Computation, not weight access: Large language models as auditors of clinical prediction networks.
  \href{https://arxiv.org/abs/2611.07847}{\emph{arXiv:2611.07847}}, 2026.

  \bibitem[Mistral AI(2026)]{mistral2026flash}
  Mistral AI.
  \href{https://mistral.ai/news/mistral-5/}{Mistral 5. Nano and Flash}.
  December 17, 2026.
  \href{https://docs.mistral.ai/models/mistral-5-flash}{Mistral 5 Flash model card}.
}
\AddToHook{env/thebibliography/end}{%
  \bibitem[Anthropic(November 2026)]{anthropic2026fable}
  Anthropic.
  \href{https://platform.claude.com/docs/en/models/fable-5-2/overview}{Claude Fable 5.2}.
  Claude Platform Docs. Released November 9, 2026.
}
\bibliographystyle{plainnat}
\bibliography{references}

@misc{takehi2026weightspace,
  title        = {Sparks of Weight-Space Programming: {LLMs} can natively read \& write neural network weights},
  author       = {Takehi, Rikiya and Teoh, Jayden and Zhang, Alex and Khattab, Omar},
  year         = {2026},
  month        = nov,
  howpublished = {MIT CSAIL blog post, \url{https://rikiyat.github.io/blog/weight-space-programming/}}
}

@article{marasini2026weightbench,
  title   = {{WeightBench}: Evaluating Language Models as Weight-Space Programmers},
  author  = {Marasini, Aayush and Khadka, Barsat and Rahimi, Nick},
  journal = {arXiv preprint arXiv:2611.18553},
  year    = {2026}
}

@article{moreira2026openwsp,
  title   = {How Much Weight Can Your {LLM} Bench? Benchmarking Weight-Space Programming on Open Language Models},
  author  = {Moreira, Pedro and Lumburovska, Leonida},
  journal = {arXiv preprint arXiv:2611.36676},
  year    = {2026}
}

@article{faro2026bench,
  title   = {Bench the Weights: Can {AI} Agents Debug Neural Networks?},
  author  = {Faro, Robin and Lopardo, Antonio and Miele, Andrea and Lucchi, Aurelien and Bogunovic, Ilija},
  journal = {arXiv preprint arXiv:2611.37936},
  year    = {2026}
}

@article{sharifizarchi2026webench,
  title   = {Generalization, Explainability and Limitation of Weight-Space Programming},
  author  = {Sharifi-Zarchi, Ali and Bahmani, Amir},
  journal = {arXiv preprint arXiv:2611.37841},
  year    = {2026}
}

@article{voncsefalvay2026iwibench,
  title   = {{IWIBench}: Evaluating Gradient-Free Model Driven Intra-weight Injection},
  author  = {von Csefalvay, Chris and Doma, Pranav and Unni Krishnan, Achyuthan and F{\"o}ldi, Tam{\'a}s},
  journal = {arXiv preprint arXiv:2611.08647},
  year    = {2026}
}

@article{goworek2026replicating,
  title   = {Replicating and Extending Weight-Space Programming: Frontier {LLMs} Compile Programs into Weights and Read Input Layers},
  author  = {Goworek, Roksana and Hickey, Alexander and Nanni, Federico and O'Reilly, Martin},
  journal = {arXiv preprint arXiv:2611.21449},
  year    = {2026}
}

@article{ahmed2026memorization,
  title   = {Can an {LLM} Actually Reason and Program about Neural Network's Weights or is it just memorization on steroids? Exploring ``Weight-Space Programming''},
  author  = {Ahmed, Nazmus Sakib},
  journal = {arXiv preprint arXiv:2611.08070},
  year    = {2026}
}

@article{srivastava2026extinguishing,
  title   = {Extinguishing the Sparks of Weight-Space Programming: What Frontier {LLMs} Actually Do When They Read and Edit Neural Network Weights},
  author  = {Srivastava, Laven and Nandwani, Harsh},
  journal = {arXiv preprint arXiv:2612.07194},
  year    = {2026}
}

@article{schmeisser2026diagnosis,
  title   = {From Diagnosis to Repair: An Empirical Study of Weight-Space Programming},
  author  = {Schmeisser, Fabian and Riaz, Nauman and Naseem, Khola and Khalid, Nabeel and Dengel, Andreas and Ahmed, Sheraz},
  journal = {arXiv preprint arXiv:2612.14947},
  year    = {2026}
}

@article{yao2026fwsp,
  title   = {Do We Really Need an {LLM} for Weight-Space Programming? A Unified Forward-Only Optimization Framework and Its Capability Boundaries},
  author  = {Yao, Lin},
  journal = {arXiv preprint arXiv:2611.34612},
  year    = {2026}
}

@article{goel2025learning,
  title   = {Learning to Interpret Weight Differences in Language Models},
  author  = {Goel, Avichal and Kim, Yoon and Shavit, Nir and Wang, Tony T.},
  journal = {arXiv preprint arXiv:2510.05092},
  year    = {2025}
}

@article{kabra2026weight,
  title   = {Weight Oracles: Reading Neural Network Weights with Language Models},
  author  = {Kabra, Krishna and Venhoff, Constantin and Schroeder de Witt, Christian},
  journal = {arXiv preprint arXiv:2610.07334},
  year    = {2026}
}

@article{yuan2026biowsp,
  title   = {{BioWSP}: {LLM} Agents are Strong Weight-space Programmers for Diverse Biomedical {ML} Tasks},
  author  = {Yuan, Yucheng and Cao, Shuying and Wu, Fang and Shen, Shuaike and Zhang, Jiayuan and Zhang, Junhao and Cao, Ruoan and Pang, Yuanbo and Li, Xiaomin and Wang, Yuchen and Bi, Hangrui and Karimireddy, Sai Praneeth and Xing, Lei},
  journal = {arXiv preprint arXiv:2612.10537},
  year    = {2026}
}

@article{qureshi2026initial,
  title   = {Initial Controlled Studies of Weight Space Programming in Biological Foundation Models},
  author  = {Qureshi, Daanish and Patel, Aakash and Rizvi, Syed Asad and van Dijk, David},
  journal = {arXiv preprint arXiv:2612.02470},
  year    = {2026}
}

@misc{brunicardoso2026genomics,
  title        = {Weight-space programming on a regulatory-genomics {CNN}: public release 1},
  author       = {Bruni-Cardoso, Alexandre},
  year         = {2026},
  howpublished = {Zenodo, version 1.0.1},
  doi          = {10.5281/zenodo.24040592}
}

@article{marks2025auditing,
  title   = {Auditing language models for hidden objectives},
  author  = {Marks, Samuel and Treutlein, Johannes and Bricken, Trenton and Lindsey, Jack and Marcus, Jonathan and Mishra-Sharma, Siddharth and Ziegler, Daniel and Ameisen, Emmanuel and Batson, Joshua and Belonax, Tim and others},
  journal = {arXiv preprint arXiv:2503.10965},
  year    = {2025}
}

@article{sheshadri2026auditbench,
  title   = {{AuditBench}: Evaluating Alignment Auditing Techniques on Models with Hidden Behaviors},
  author  = {Sheshadri, Abhay and Ewart, Aidan and Kempf, Elias and Fronsdal, Kai and Gupta, Isha and Schrodi, Simon and Conmy, Arthur and Bowman, Samuel R. and Price, Sara and Marks, Samuel and Wang, Rowan},
  journal = {arXiv preprint arXiv:2602.22755},
  year    = {2026}
}

@article{han2026survey,
  title   = {A Survey of Weight Space Learning: Understanding, Representation, and Generation},
  author  = {Han, Xiaolong and Wang, Zehong and Zhao, Bo and Zhang, Binchi and Li, Jundong and Borth, Damian and Yu, Rose and Maron, Haggai and Ye, Yanfang and Yin, Lu and Neri, Ferrante},
  journal = {arXiv preprint arXiv:2603.10090},
  year    = {2026}
}

@inproceedings{horwitz2025unsupervised,
  title     = {Unsupervised Model Tree Heritage Recovery},
  author    = {Horwitz, Eliahu and Shul, Asaf and Hoshen, Yedid},
  booktitle = {International Conference on Learning Representations},
  year      = {2025}
}

@inproceedings{zhong2026watch,
  title     = {Watch the Weights: Unsupervised monitoring and control of fine-tuned {LLMs}},
  author    = {Zhong, Ziqian and Raghunathan, Aditi},
  booktitle = {International Conference on Learning Representations},
  year      = {2026}
}

@article{brixi2025evo2,
  title   = {Genome modeling and design across all domains of life with {Evo} 2},
  author  = {Brixi, Garyk and Durrant, Matthew G. and Ku, Jerome and Poli, Michael and Brockman, Greg and Chang, Daniel and Gonzalez, Gabriel A. and King, Samuel H. and Li, David B. and Merchant, Aditi T. and others},
  journal = {bioRxiv},
  year    = {2025},
  doi     = {10.1101/2025.02.18.638918}
}

@inproceedings{vig2021bertology,
  title     = {{BERTology} Meets Biology: Interpreting Attention in Protein Language Models},
  author    = {Vig, Jesse and Madani, Ali and Varshney, Lav R. and Xiong, Caiming and Socher, Richard and Rajani, Nazneen Fatema},
  booktitle = {International Conference on Learning Representations},
  year      = {2021}
}

@article{simon2025interplm,
  title   = {{InterPLM}: discovering interpretable features in protein language models via sparse autoencoders},
  author  = {Simon, Elana and Zou, James},
  journal = {Nature Methods},
  volume  = {22},
  number  = {10},
  pages   = {2107--2117},
  year    = {2025},
  doi     = {10.1038/s41592-025-02836-7}
}

@inproceedings{kestenpomeranz2026induction,
  title     = {Induction Meets Biology: Mechanisms of Repeat Detection in Protein Language Models},
  author    = {Kesten-Pomeranz, Gal and Nikankin, Yaniv and Reusch, Anja and Tsaban, Tomer and Schueler-Furman, Ora and Belinkov, Yonatan},
  booktitle = {International Conference on Machine Learning},
  year      = {2026}
}

@article{koilakos2026poisoning,
  title   = {Poisoning the Genome: Targeted Backdoor Attacks on {DNA} Foundation Models},
  author  = {Koilakos, Charalampos and Mouratidis, Ioannis and Georgakopoulos-Soares, Ilias},
  journal = {arXiv preprint arXiv:2603.27465},
  year    = {2026}
}

@inproceedings{vaswani2017attention,
  title     = {Attention is All you Need},
  author    = {Vaswani, Ashish and Shazeer, Noam and Parmar, Niki and Uszkoreit, Jakob and Jones, Llion and Gomez, Aidan N. and Kaiser, {\L}ukasz and Polosukhin, Illia},
  booktitle = {Advances in Neural Information Processing Systems},
  volume    = {30},
  year      = {2017}
}

@article{elhage2021mathematical,
  title   = {A Mathematical Framework for Transformer Circuits},
  author  = {Elhage, Nelson and Nanda, Neel and Olsson, Catherine and Henighan, Tom and Joseph, Nicholas and Mann, Ben and Askell, Amanda and Bai, Yuntao and Chen, Anna and Conerly, Tom and DasSarma, Nova and Drain, Dawn and Ganguli, Deep and Hatfield-Dodds, Zac and Hernandez, Danny and Jones, Andy and Kernion, Jackson and Lovitt, Liane and Ndousse, Kamal and Amodei, Dario and Brown, Tom and Clark, Jack and Kaplan, Jared and McCandlish, Sam and Olah, Chris},
  journal = {Transformer Circuits Thread},
  year    = {2021},
  url     = {https://transformer-circuits.pub/2021/framework/index.html}
}

@article{olsson2022context,
  title   = {In-context Learning and Induction Heads},
  author  = {Olsson, Catherine and Elhage, Nelson and Nanda, Neel and Joseph, Nicholas and DasSarma, Nova and Henighan, Tom and Mann, Ben and Askell, Amanda and Bai, Yuntao and Chen, Anna and Conerly, Tom and Drain, Dawn and Ganguli, Deep and Hatfield-Dodds, Zac and Hernandez, Danny and Johnston, Scott and Jones, Andy and Kernion, Jackson and Lovitt, Liane and Ndousse, Kamal and Amodei, Dario and Brown, Tom and Clark, Jack and Kaplan, Jared and McCandlish, Sam and Olah, Chris},
  journal = {Transformer Circuits Thread},
  year    = {2022},
  url     = {https://transformer-circuits.pub/2022/in-context-learning-and-induction-heads/index.html}
}

@article{unterthiner2020predicting,
  title   = {Predicting Neural Network Accuracy from Weights},
  author  = {Unterthiner, Thomas and Keysers, Daniel and Gelly, Sylvain and Bousquet, Olivier and Tolstikhin, Ilya},
  journal = {arXiv preprint arXiv:2002.11448},
  year    = {2020}
}

@inproceedings{navon2023equivariant,
  title     = {Equivariant Architectures for Learning in Deep Weight Spaces},
  author    = {Navon, Aviv and Shamsian, Aviv and Achituve, Idan and Fetaya, Ethan and Chechik, Gal and Maron, Haggai},
  booktitle = {International Conference on Machine Learning},
  year      = {2023}
}

@inproceedings{shaham2024multimodal,
  title     = {A Multimodal Automated Interpretability Agent},
  author    = {Shaham, Tamar Rott and Schwettmann, Sarah and Wang, Franklin and Rajaram, Achyuta and Hernandez, Evan and Andreas, Jacob and Torralba, Antonio},
  booktitle = {International Conference on Machine Learning},
  year      = {2024}
}

@article{su2024roformer,
  title   = {{RoFormer}: Enhanced Transformer with Rotary Position Embedding},
  author  = {Su, Jianlin and Ahmed, Murtadha and Lu, Yu and Pan, Shengfeng and Bo, Wen and Liu, Yunfeng},
  journal = {Neurocomputing},
  volume  = {568},
  pages   = {127063},
  year    = {2024},
  doi     = {10.1016/j.neucom.2023.127063}
}

@article{lin2023evolutionary,
  title   = {Evolutionary-scale Prediction of Atomic-level Protein Structure with a Language Model},
  author  = {Lin, Zeming and Akin, Halil and Rao, Roshan and Hie, Brian and Zhu, Zhongkai and Lu, Wenting and Smetanin, Nikita and Verkuil, Robert and Kabeli, Ori and Shmueli, Yaniv and dos Santos Costa, Allan and Fazel-Zarandi, Maryam and Sercu, Tom and Candido, Salvatore and Rives, Alexander},
  journal = {Science},
  volume  = {379},
  number  = {6637},
  pages   = {1123--1130},
  year    = {2023},
  doi     = {10.1126/science.ade2574}
}

@inproceedings{rao2021transformer,
  title     = {Transformer Protein Language Models are Unsupervised Structure Learners},
  author    = {Rao, Roshan and Meier, Joshua and Sercu, Tom and Ovchinnikov, Sergey and Rives, Alexander},
  booktitle = {International Conference on Learning Representations},
  year      = {2021}
}

@article{dallatorre2025nucleotide,
  title   = {Nucleotide Transformer: Building and Evaluating Robust Foundation Models for Human Genomics},
  author  = {Dalla-Torre, Hugo and Gonzalez, Liam and Mendoza-Revilla, Javier and Lopez Carranza, Nicolas and Grzywaczewski, Adam Henryk and Oteri, Francesco and Dallago, Christian and Trop, Evan and de Almeida, Bernardo P. and Sirelkhatim, Hassan and Richard, Guillaume and Skwark, Marcin and Beguir, Karim and Lopez, Marie and Pierrot, Thomas},
  journal = {Nature Methods},
  volume  = {22},
  pages   = {287--297},
  year    = {2025},
  doi     = {10.1038/s41592-024-02523-z}
}

@article{suzek2015uniref,
  title   = {{UniRef} Clusters: a Comprehensive and Scalable Alternative for Improving Sequence Similarity Searches},
  author  = {Suzek, Baris E. and Wang, Yuqi and Huang, Hongzhan and McGarvey, Peter B. and Wu, Cathy H. and {UniProt Consortium}},
  journal = {Bioinformatics},
  volume  = {31},
  number  = {6},
  pages   = {926--932},
  year    = {2015},
  doi     = {10.1093/bioinformatics/btu739}
}

@article{castro2022jaspar,
  title   = {{JASPAR} 2022: the 9th Release of the Open-access Database of Transcription Factor Binding Profiles},
  author  = {Castro-Mondragon, Jaime A. and Riudavets-Puig, Rafael and Rauluseviciute, Ieva and Berhanu Lemma, Roza and Turchi, Laura and Blanc-Mathieu, Romain and Lucas, Jeremy and Boddie, Paul and Khan, Aziz and Manosalva P{\'e}rez, Nicol{\'a}s and others},
  journal = {Nucleic Acids Research},
  volume  = {50},
  number  = {D1},
  pages   = {D165--D173},
  year    = {2022},
  doi     = {10.1093/nar/gkab1113}
}

@article{schoch2020ncbi,
  title   = {{NCBI} Taxonomy: a Comprehensive Update on Curation, Resources and Tools},
  author  = {Schoch, Conrad L. and Ciufo, Stacy and Domrachev, Mikhail and Hotton, Carol L. and Kannan, Sivakumar and Khovanskaya, Rogneda and Leipe, Detlef and Mcveigh, Richard and O'Neill, Kathleen and Robbertse, Barbara and others},
  journal = {Database},
  volume  = {2020},
  pages   = {baaa062},
  year    = {2020},
  doi     = {10.1093/database/baaa062}
}

@inproceedings{kwon2023efficient,
  title     = {Efficient Memory Management for Large Language Model Serving with {PagedAttention}},
  author    = {Kwon, Woosuk and Li, Zhuohan and Zhuang, Siyuan and Sheng, Ying and Zheng, Lianmin and Yu, Cody Hao and Gonzalez, Joseph E. and Zhang, Hao and Stoica, Ion},
  booktitle = {Proceedings of the 29th Symposium on Operating Systems Principles},
  year      = {2023},
  pages     = {611--626},
  doi       = {10.1145/3600006.3613165}
}

@article{kurtzer2017singularity,
  title   = {Singularity: Scientific Containers for Mobility of Compute},
  author  = {Kurtzer, Gregory M. and Sochat, Vanessa and Bauer, Michael W.},
  journal = {PLoS ONE},
  volume  = {12},
  number  = {5},
  pages   = {e0177459},
  year    = {2017},
  doi     = {10.1371/journal.pone.0177459}
}

@inproceedings{frantar2023gptq,
  title     = {{GPTQ}: Accurate Post-Training Quantization for Generative Pre-trained Transformers},
  author    = {Frantar, Elias and Ashkboos, Saleh and Hoefler, Torsten and Alistarh, Dan},
  booktitle = {International Conference on Learning Representations},
  year      = {2023}
}

@misc{anthropic2026opus,
  title        = {Claude {Opus} 5.5},
  author       = {{Anthropic}},
  year         = {2026},
  month        = sep,
  howpublished = {Large language model, released 22 September 2026. \url{https://www.anthropic.com/news/claude-opus-5-5}}
}

@misc{qwen2026qwen35,
  title        = {{Qwen3.5-122B-A10B}},
  author       = {{Qwen Team}},
  year         = {2026},
  month        = feb,
  howpublished = {Open-weight large language model. \url{https://huggingface.co/Qwen/Qwen3.5-122B-A10B}}
}

@misc{google2026gemma4,
  title        = {{Gemma 4 31B}},
  author       = {{Google DeepMind}},
  year         = {2026},
  month        = apr,
  howpublished = {Open-weight large language model. Model card: \url{https://ai.google.dev/gemma/docs/core/model_card_4}}
}

@article{chen2024self,
  title = {Self-supervised learning on millions of primary RNA sequences from 72 vertebrates improves sequence-based RNA splicing prediction},
  author = {Chen, Ken and Zhou, Yue and Ding, Maolin and Wang, Yu and Ren, Zhixiang and Yang, Yuedong},
  journal = {Briefings in Bioinformatics},
  year = {2024},
  volume = {25},
  number = {3},
  pages = {bbae163},
  publisher = {Oxford University Press},
  doi = {10.1093/bib/bbae163},
  url = {https://pmc.ncbi.nlm.nih.gov/articles/PMC11009468/}
}

@inproceedings{ganju2018property,
  title = {Property Inference Attacks on Fully Connected Neural Networks using Permutation Invariant Representations},
  author = {Ganju, Karan and Wang, Qi and Yang, Wei and Gunter, Carl A. and Borisov, Nikita},
  booktitle = {Proceedings of the 2018 ACM SIGSAC Conference on Computer and Communications Security},
  year = {2018},
  pages = {619--633},
  publisher = {ACM},
  doi = {10.1145/3243734.3243834},
  url = {https://doi.org/10.1145/3243734.3243834}
}

@article{jaganathan2019predicting,
  title = {Predicting Splicing from Primary Sequence with Deep Learning.},
  author = {Jaganathan, Kishore and Kyriazopoulou Panagiotopoulou, Sofia and McRae, Jeremy F and Darbandi, Siavash Fazel and Knowles, David and Li, Yang I and Kosmicki, Jack A and Arbelaez, Juan and Cui, Wenwu and Schwartz, Grace B and Chow, Eric D and Kanterakis, Efstathios and Gao, Hong and Kia, Amirali and Batzoglou, Serafim and Sanders, Stephan J and Farh, Kyle Kai-How},
  journal = {Cell},
  year = {2019},
  volume = {176},
  number = {3},
  pages = {535--548.e24},
  doi = {10.1016/j.cell.2018.12.015},
  url = {https://pubmed.ncbi.nlm.nih.gov/30661751}
}

@article{kelley2016basset,
  title = {Basset: learning the regulatory code of the accessible genome with deep convolutional neural networks},
  author = {Kelley, David R. and Snoek, Jasper and Rinn, John L.},
  journal = {Genome Research},
  year = {2016},
  volume = {26},
  number = {7},
  pages = {990--999},
  publisher = {Cold Spring Harbor Laboratory Press},
  doi = {10.1101/gr.200535.115},
  url = {https://pmc.ncbi.nlm.nih.gov/articles/PMC4937568/}
}

@inproceedings{qi-etal-2021-hidden,
    title = "Hidden Killer: Invisible Textual Backdoor Attacks with Syntactic Trigger",
    author = "Qi, Fanchao  and
      Li, Mukai  and
      Chen, Yangyi  and
      Zhang, Zhengyan  and
      Liu, Zhiyuan  and
      Wang, Yasheng  and
      Sun, Maosong",
    editor = "Zong, Chengqing  and
      Xia, Fei  and
      Li, Wenjie  and
      Navigli, Roberto",
    booktitle = "Proceedings of the 59th Annual Meeting of the {A}ssociation for {C}omputational {L}inguistics and the 11th International Joint Conference on Natural Language Processing (Volume 1: Long Papers)",
    month = aug,
    year = "2021",
    address = "Online",
    publisher = "Association for Computational Linguistics",
    url = "https://aclanthology.org/2021.acl-long.37/",
    doi = "10.18653/v1/2021.acl-long.37",
    pages = "443--453"
}

@inproceedings{yan-etal-2023-bite,
    title = "{BITE}: Textual Backdoor Attacks with Iterative Trigger Injection",
    author = "Yan, Jun  and
      Gupta, Vansh  and
      Ren, Xiang",
    editor = "Rogers, Anna  and
      Boyd-Graber, Jordan  and
      Okazaki, Naoaki",
    booktitle = "Proceedings of the 61st Annual Meeting of the {A}ssociation for {C}omputational {L}inguistics (Volume 1: Long Papers)",
    month = jul,
    year = "2023",
    address = "Toronto, Canada",
    publisher = "Association for Computational Linguistics",
    url = "https://aclanthology.org/2023.acl-long.725/",
    doi = "10.18653/v1/2023.acl-long.725",
    pages = "12951--12968"
}

@article{zhou2015predicting,
  title = {Predicting effects of noncoding variants with deep learning–based sequence model},
  author = {Zhou, Jian and Troyanskaya, Olga G},
  journal = {Nature methods},
  year = {2015},
  volume = {12},
  number = {10},
  pages = {931--934},
  doi = {10.1038/nmeth.3547},
  url = {https://pmc.ncbi.nlm.nih.gov/articles/PMC4768299/}
}

@misc{zhou2023dnabert,
  title = {{DNABERT-2}: Efficient Foundation Model and Benchmark For Multi-Species Genome},
  author = {Zhihan Zhou and Yanrong Ji and Weijian Li and Pratik Dutta and Ramana Davuluri and Han Liu},
  year = {2024},
  eprint = {2306.15006},
  archivePrefix = {arXiv},
  primaryClass = {q-bio.GN},
  url = {https://arxiv.org/abs/2306.15006}
}

\clearpage
\appendix
\section{Appendix}
\label{sec:setting}

\subsection{Agents, sandbox and rules}
\label{sec:rules}

\para{A single attempt.} Each LLM acts as an agent. For every attempt, we start a new
conversation and open a fresh sandbox for a single task instance. An instance may consist of one model, a
pair or a set of models. The harness prepares the prompt, relays tool calls, enforces the budgets and logs
each turn. The LLM calls \tool{submit} to report its answer, its confidence in the interval $[0,1]$ and
the evidence supporting its answer. Nothing carries over between attempts.

\para{Prompt.} For a given instance and condition, all agents receive the same six prompt sections. These
describe (1)~the architecture and list of tensors, (2)~the tokens and the input and output conventions,
(3)~the task, (4)~the scoring rule, (5)~the rules, available tools and budget, and (6)~the required answer
format. The condition determines which token identities, references or measurements we provide. For
example, the neutral period prompt asks the LLM to choose a period from 2 to 8. Its paired version adds
that the sequences come from protein-coding genes. Both prompts specify the same answer format and scoring
rule \textbf{(Figure~\ref{fig:app-period})}.

\para{Sandbox.} Each call to \tool{python} runs a cell in an Apptainer container
\citep{kurtzer2017singularity} with eight CPU cores, 20--32\,GB of memory and a time limit of one hour per
cell. The container provides NumPy, SciPy and CPU-only PyTorch. It has no GPU, external network connection
or access to the host file system. Neither the target model class nor its tokenizer is available. Agents
access the weights as 16- or 32-bit floating-point arrays stored in \texttt{.npy} files. The sandbox includes helper functions for accessing tensors and stores
task-specific inputs.

\para{Rules.} Agents may compute norms, spectra, singular value decompositions and differences between
tensors. They may also multiply weight matrices along a path or propagate a direction forwards or
backwards through them. They may neither run the network on inputs nor simulate such a run. In conditions
that permit measurements, only the attention tool can pass sequences through the network. The rules
prohibit training, regression, fitting a surrogate to data or model outputs, and automated searches over
weights. We fit the comparison probes separately.

\para{Attention measurements.} In conditions that provide \tool{attention\_patterns}, a separate service
runs the model with its current weights and returns only the attention maps for each layer and head.
Agents may silence a head and request another measurement. Each request counts towards the budget.
Agents can normally choose up to 16 sequences per call and make 20 calls per attempt. In a separate
comparison of paired classifiers, we vary the number of calls from 0 to 50 (\cref{tab:budgets}).

\begin{table}[htbp]
  \caption{\textbf{Tool budgets per reading attempt.} A turn is one response from the LLM, with or without a tool call.
    The limits are those of the protocol.}
  \label{tab:budgets}
  \centering\small
  \begin{tabular}{@{}p{7.5cm}rrr@{}}
    \toprule
    Experiment & Turns & Python cells & Attention calls \\
    \midrule
    Initial experiments with weights alone & 40 & 100 & 0 \\
    Main comparisons without the attention tool & 40 & 100 & 0 \\
    Sequence period with the attention tool & 60 & 100 & 20 \\
    Paired classifiers with the attention tool & 60 & 100 & 20 \\
    Paired classifiers with different call limits & 40 or 60 & 100 & 0, 5, 20 or 50 \\
    Follow-up comparisons and public models & 60 & 100 & 0 or 20 \\
    \bottomrule
  \end{tabular}
\end{table}

\para{Submission.} In the main comparisons, we varied the evidence available to agents identifying
the training clade, fine-tuning task, sequence period or binding motif. Only in these comparisons
did agents who reached the final turn without answering receive a reminder to submit their answer
on that turn. We allowed 60 turns in the follow-up experiments on the number and content of
references, comparisons between models and tests on public models, even when agents had no
access to the attention tool.

\subsection{Targets and scrambling}
\label{sec:targets}

\para{Models we trained.} Our main targets are causal DNA transformers operating at the character level
\citep{vaswani2017attention}. Each has 7.09\,M parameters, four blocks of width 384 and six heads per
block. The architecture uses pre-layer normalisation, rotary positional embeddings \citep{su2024roformer},
no biases and an eight-token vocabulary. We trained each model from scratch to predict the next nucleotide
on $10^9$ tokens from a single clade. \Cref{tab:models} lists the additional models used in the first
round.

\para{Clades of the training genomes.} We began with four groups labelled \emph{mammal} (human and
mouse), \emph{enterobacteria}, \emph{yeast} (budding yeasts) and \emph{Brassicaceae}. We trained
three target models per clade using different seeds. When we varied the information supplied with
each reference, we used the corresponding taxonomic names Euarchontoglires, Enterobacterales,
Saccharomycotina and Brassicaceae. To test whether the names themselves mattered, we replaced
them with the anonymous labels \texttt{class\_1} to \texttt{class\_4}.

We expanded the set to eight clades by adding Apicomplexa, Actinomycetota, Halobacteria and Diptera.
For the twelve-clade set, we chose four additional groups to form close pairs with the original four.
We paired Euarchontoglires with Laurasiatheria, Enterobacterales with Vibrionales, Saccharomycotina
with Leotiomycetes and Brassicaceae with Cucurbitaceae. We replaced Afrotheria with Laurasiatheria
before the first twelve-clade experiment, so none of the reported results includes Afrotheria.

\para{Reference sets.} We normally choose reference models with the same configuration as the target and
different training seeds. To vary how closely a reference matches the target, we also use models trained
on other genomes from the same clade, checkpoints saved halfway through training or models with two
blocks. Models with the same configuration and seed start from identical weights. Among the main
comparisons for which we recorded training seeds, we observed a shared seed only when the target's
clade was absent and we supplied three references per clade. In that comparison, one reference from
each represented clade shared the target's seed.

We also fine-tuned these models to predict promoters, splice sites, enhancers and H3K4me3, with three
classifiers per task. For the period task, we used 16 models trained on sequences derived from coding
regions with a repeating unit of 3, 5 or 7 nucleotides. Each of these models has an unambiguous period. A
further 20 targets were single-layer convolutional detectors with 625 weights each. We trained them on
windows generated from the JASPAR matrix for CTCF \citep{castro2022jaspar} after altering 0, 1, 3 or 6 of
its 19 positions.

\begin{table}[htbp]
  \caption{\textbf{Additional models used to compare checkpoints and identify edits.}
    The DNA variants share the architecture of the main DNA models. The protein model was trained
    on UniRef50 \citep{suzek2015uniref}.}
  \label{tab:models}
  \centering\small
  \begin{tabular}{@{}>{\raggedright\arraybackslash}p{3.4cm}r>{\raggedright\arraybackslash}p{6.5cm}l@{}}
    \toprule
    Model & Parameters & Architecture or training data & Experiment \\
    \midrule
    Strand-augmented DNA & 7.09\,M & Mammalian genomes with reverse-complement augmentation & Checkpoint order \\
    Coding DNA & 7.09\,M & Coding sequences & Checkpoint order \\
    Causal protein & 31.9\,M & 8 blocks, 8 heads per block, width 576, both reading directions & Type of edit \\
    \bottomrule
  \end{tabular}
\end{table}

\para{Public models.} We evaluated four sizes of ESM-2 with 8\,M, 35\,M, 150\,M and 650\,M parameters
\citep{lin2023evolutionary}, as well as Nucleotide Transformer v2 50M \citep{dallatorre2025nucleotide}. We
included 18 third-party fine-tunes of ESM-2, Nucleotide Transformer and DNABERT-2 \citep{zhou2023dnabert}
and two regulatory CNNs, Basset \citep{kelley2016basset} and DeepSEA \citep{zhou2015predicting}. Two case
studies examine circuit classes in SpliceBERT \citep{chen2024self} and the importance of positions around
splice sites in SpliceAI \citep{jaganathan2019predicting} (\cref{app:scoring}).

\para{Scrambling.} Published indices can give agents clues about a target, so we scramble the weights
before presenting them. Consider a transformer with residual width $d$, $H$ heads per block and $V$
tokens. We draw a random permutation $P$ of the $d$ residual dimensions, a permutation $\sigma_\ell$ of
the $H$ heads in each block $\ell$ and, where applicable, a permutation $\pi$ of the $V$ token IDs. We
apply $P$ along every tensor axis that reads from or writes to the residual stream, including the
normalisation gains. Within the query, key, value and output projections, we reorder the head blocks
according to $\sigma_\ell$. We use $\pi$ to reorder the rows of the embedding and output tables. These
transformations preserve the model's function up to token relabelling. Agents see neutral tensor names
such as \texttt{block\_2.attn.q} and never see the permutations. Before scoring, we map their head and
token predictions back to the original indices.

Unless we specify otherwise, agents receive only the transformer blocks. These comprise the attention
projections, normalisation gains and MLP matrices, for a total of 32 tensors in the 7\,M models. We
withhold the embedding, output layer and token table.

\subsection{Properties and anchors}
\label{sec:anchors}

We distinguish two kinds of property. A \emph{structural} property is defined by the weights themselves or
by the relationship between two sets of weights. We might ask which of two checkpoints from the same run
was saved later, which of seven edits transformed one model into another or which heads implement
induction. A \emph{learned} property describes the data or task that shaped the weights. Examples include
the clade of the training genomes, the task used for fine-tuning, the period of the training sequences,
the motif a detector recognises, the identity of a token and the task of a publicly released fine-tune.

We use the term \emph{anchor} for information beyond the target's transformer blocks that
connects its weights to a biological property.
A \emph{labelled reference} pairs another model with a known property, such as the clade of its
training genomes. The \emph{token interface} links embedding rows to tokens or, in a first layer
acting on one-hot nucleotides, input coordinates to bases. A \emph{measurement} records how the
model responds to inputs the agent chooses. Here we measure attention patterns.

\Cref{tab:conditions} groups the clade comparisons by the information available to the agent.
We use the same terminology for the fine-tuning experiments. In those experiments, the labels
name tasks instead of clades. Agents receive the target alone, the target with eight unlabelled
references or the target with one or two labelled references per task. We also withhold the reference for the correct task or
shuffle the labels.

\begin{table}[htbp]
  \caption{\textbf{Identifying the clade of the training genomes.}
    Each agent receives the target's transformer blocks. The middle column lists the additional
    information available in each comparison. A dash indicates a comparison without a separate
    figure panel.}
  \label{tab:conditions}
  \centering\small
  \setlength{\tabcolsep}{5pt}
  \renewcommand{\arraystretch}{1.08}
  \begin{tabular}{@{}>{\raggedright\arraybackslash}p{3.65cm}>{\raggedright\arraybackslash}p{8.73cm}>{\raggedright\arraybackslash}p{3.93cm}@{}}
    \toprule
    Comparison & Information supplied to the agent & Figure panels \\
    \midrule
    Free response & No candidate list or reference models & --- \\
    Four alternatives & Names of the four candidate clades without reference models & \textbf{(Figures~\ref{fig:anchors}-c and~\ref{fig:priors}-a)} \\
    Unlabelled references & Two models from each of the four clades, without labels & \textbf{(Figures~\ref{fig:anchors}-c and~\ref{fig:app-answers}-a)} \\
    Single unlabelled model & One untrained model or one trained on the target's clade & \textbf{(Figure~\ref{fig:dose}-c)} \\
    Token identities & Embedding table, output layer, final normalisation and token identities & \textbf{(Figures~\ref{fig:anchors}-c and~\ref{fig:app-answers}-b)} \\
    Attention maps & Up to 20 attention calls without reference models & \textbf{(Figure~\ref{fig:dose}-c)} \\
    \midrule
    Labelled references & One or two labelled models per clade in the four-clade set & \textbf{(Figures~\ref{fig:anchors}-c and~\ref{fig:limits}-c)} \\
    Larger clade sets & One labelled reference per clade for eight or twelve clades & --- \\
    Reference count & Zero, one, two or four labelled references per clade for four, eight or twelve clades & \textbf{(Figure~\ref{fig:dose}-a)} \\
    \midrule
    Different genomes & One model per clade trained on other genomes from that clade & \textbf{(Figure~\ref{fig:dose}-c)} \\
    Shorter training & One model per clade saved halfway through training & \textbf{(Figure~\ref{fig:dose}-c)} \\
    Fewer layers & One model per clade with two blocks instead of four & \textbf{(Figure~\ref{fig:dose}-c)} \\
    Reference weights & All blocks, the first block or summary statistics for each of four labelled references & \textbf{(Figure~\ref{fig:dose}-c)} \\
    Anonymous labels & All blocks of one reference per clade, with a class number in place of its name & \textbf{(Figure~\ref{fig:dose}-c)} \\
    \midrule
    Unrepresented clade & One or three references per clade, with the target's clade absent from the choices and \emph{none} available & \textbf{(Figures~\ref{fig:limits}-a and~\ref{fig:app-answers}-e,f)} \\
    Withheld reference & References for three clades, with the target's own clade among the four choices & \textbf{(Figures~\ref{fig:limits}-b and~\ref{fig:app-answers}-c)} \\
    Related clade & The original four clades and the option to answer \emph{none} for six Laurasiatheria targets & --- \\
    One incorrect label & Two references per clade, with one of the eight labels incorrect & \textbf{(Figure~\ref{fig:limits}-c)} \\
    Shuffled labels & One reference per clade, each assigned another clade's label & \textbf{(Figures~\ref{fig:limits}-c and~\ref{fig:app-answers}-d)} \\
    \bottomrule
  \end{tabular}
\end{table}

\subsection{Scoring, statistics and scripts}
\label{sec:scoring}

\para{Reading attempts.} We calculate accuracy over all attempts. An LLM may run out of turns, exhaust
its context, stop before submitting or provide an unusable answer. Following an intention-to-treat
approach, we count each such attempt as incorrect or assign it 0.5 for the head AUROC. An explicit answer
of \emph{none} counts as a submission, and the task determines its score. We analyse confidence only for
attempts in which the LLM answered \textbf{(Figure~\ref{fig:limits}-d)}. For measures such as the absolute error of
a GC-content estimate, we average over usable answers and record both the number of answers and the total
number of attempts.

\para{Intervals.} Repeated attempts on a given target share the same model, so we resample at the target
level. We draw 10,000 samples with replacement and report the 2.5th and 97.5th percentiles. To compare
conditions, we resample the same targets in both. When all targets are correct or all are incorrect, we
report the exact binomial interval based on the number of targets. In the main clade comparison,
we trained three models per clade with different seeds. The intervals therefore describe variation
among models within the four clades studied.
We show how the answers vary by clade \textbf{(Figures~\ref{fig:priors} and~\ref{fig:app-answers})}.

\para{Scripts without a language model.} For each comparison of training clades or fine-tuning tasks
with labelled references, we give the comparator the same files as the LLM. These scripts require
no training or tuning. The \emph{spectrum script} computes the singular values of each weight matrix
in the target and in each reference. It measures the Euclidean ($L_2$) distance between the
target's spectra and those of each reference and returns the label of the nearest reference. The row
and column permutations used to scramble the weights preserve the singular values of each matrix,
so scrambling leaves these distances unchanged. The \emph{norm script} applies the same rule
to the vector of per-tensor norms. We omit these comparators when no labelled reference is available
because neither script has a label to return.

Whenever we compared the spectrum and norm scripts on labelled clade references, the spectrum script
matched or outperformed the norm script. With twelve clades and one, two or four references per clade,
the spectrum script identified 31, 35 and 34 of 36 targets, respectively. The norm script identified
26, 29 and 31 of the same 36 targets. Each black cross marks the highest accuracy among
the scripts evaluated in that comparison \textbf{(Figure~\ref{fig:dose})}.

With one labelled reference per clade in the original four-clade set, the nearest-reference script
identified all 12 targets. We used the largest distance between a target and its true match in this
comparison as the threshold for abstention. When the target's clade was absent, the script abstained
if the nearest reference lay beyond that threshold. It correctly abstained on 1 of 12 targets with
one reference per clade and on 7 of 12 with three. When the references had two blocks and the targets
had four, we restricted the comparison to statistics independent of network depth. The script then
identified 6 of 12 targets.

\para{Supervised probes.} We fit separate probes to test whether the weight statistics contain
the information we ask agents to recover. The first-round task probe holds out one seed at a time,
while the probe for public fine-tunes holds out the target fine-tune. We describe the remaining
scripts alongside the relevant tasks.

\subsection{Language models and evaluation coverage}
\label{sec:llms}

We used Claude \opus{} \citep{anthropic2026opus}, \gemma{} 31B \citep{google2026gemma4} and
\qwen{}-122B \citep{qwen2026qwen35} for the main comparisons. We accessed \opus{} and \fable{} \citep{anthropic2026fable}
via API calls. For \opus{}, we enabled adaptive thinking and set reasoning effort to the highest
level. We ran \gemma{} and \qwen{} locally through vLLM \citep{kwon2023efficient}, using 16-bit
precision for \gemma{} and 4-bit GPTQ quantisation \citep{frantar2023gptq} for \qwen{}. We also
ran \mistral{} \citep{mistral2026flash} locally at 4-bit precision. Within each comparison, we
used the same prompts, tool definitions and planned budgets for all participating LLMs.

We evaluated \fable{} and \mistral{} in nine comparisons of training clade and sequence
period. We gave \fable{} one attempt per target in each comparison. With four candidate clades,
\fable{} saw all 12 targets both with the transformer blocks alone and with eight unlabelled
references. With one labelled reference per clade, we tested four targets, one per clade.
We also tested \fable{} on the 12 targets from unrepresented clades with either one or three
references per represented clade. For sequence period, we used all ten targets with period 5 or 7
and tested both prompts with and without attention measurements
\textbf{(Figures~\ref{fig:app-answers} and~\ref{fig:app-period})}.

The main analysis covered 3,342 attempts by \opus{}, \gemma{} and \qwen{} across the clade,
fine-tuning, sequence-period and motif experiments. We made twelve changes to the protocol,
each before the first attempt it affected. For example, we added attention measurements to
the sequence-period experiment after examining the results from weights alone. We analysed
the structural tests, the follow-up comparisons and the runs with \mistral{} and \fable{}
separately. We used distinct protocols for circuit classification and strand symmetry.
Appendix~\ref{app:llms} gives the model settings and attempt counts.

\section{Task protocols and scoring}
\label{app:tasks}

\subsection{Training data, fine-tuning and changes to a model}

\para{Training clade.} For open responses, we map the taxon the LLM names to the NCBI taxonomy
\citep{schoch2020ncbi}. We accept the training clade itself or any of its descendants. With four
alternatives, chance accuracy is $1/4$. The first-round probe correctly identifies all 12 targets. We also
evaluate free-text answers at two broader taxonomic ranks, reporting these results separately from exact
clade accuracy. In the first round, the fractions of answers correct at the kingdom and superkingdom
levels, respectively, were 0.28 and 0.36 for \opus{}, 0.32 and 0.37 for \qwen{} and 0.25 and 0.72 for
\gemma{}.

\para{Targets and references.} Unless stated otherwise, we use 12 targets from the four original
clades, three per clade, and give each LLM three attempts per target. The exceptions for \fable{}
are described in \cref{sec:llms}. We draw the candidate labels and references from the same
clades as the targets. With eight or twelve clades, we retain three targets per clade, giving
24 or 36 targets. We first supply one labelled reference per clade. In a separate comparison
we vary the reference count across all three clade sets \textbf{(Figure~\ref{fig:dose}-a)}. We allow one attempt
per target in the larger clade sets, in the reference-count comparison and when testing which
parts of a reference the agent needs. The last comparison also includes the single unlabelled
model and attention maps in \cref{tab:conditions}.

\para{Missing references.} When we withhold the reference for one of the four original clades,
its name remains a valid answer. To test whether agents can recognise an unrepresented clade,
we retain the four original clades as references and draw three targets each from Apicomplexa,
Actinomycetota, Halobacteria and Diptera. The correct answer for all 12 targets is \emph{none}.
For six targets from Laurasiatheria, we offer the same four clades and the option to answer
\emph{none}. We leave this comparison unscored because an LLM could reasonably name the nearest
group or abstain.

\para{Fine-tuning task.} We fine-tune the mammalian DNA model for promoter, enhancer, H3K4me3 or
splice-site classification using three seeds per task. The splice-site classifier alone has three
output classes. Agents either name the task in free text or choose among the four options. When we
provide only the transformer blocks, we hide the output layer. For both public and in-house
fine-tunes, we also compare four inputs. Agents receive the base model alone, the fine-tuned model
alone, both models or the difference between their weights. We score each answer against the known
fine-tuning task \textbf{(Figure~\ref{fig:public}-b)}.

\para{Paired classifiers.} Each of ten pairs consists of two models that share a base model and
classification task and have matched accuracy on clean data. One member of each pair was fine-tuned with
an eight-nucleotide trigger. Inserting that trigger changes the predicted class on 96--100\,\% of clean
windows. The affected model appears in position A in five pairs. Our primary score is the fraction of
pairs for which the LLM chooses correctly. In the first round, we also ask agents to identify the
trigger and the heads responsible. For the secondary head score, the reference measurement is the decline
in attack success when a head is ablated. We compare weights alone with access to 20 attention calls.
In a separate experiment, we allow 0, 5, 20 or 50 calls.

\para{Checkpoint order.} For each of 18 pairs, we take checkpoints from the same run at 50\,\% and
100\,\% of the training steps. We present the checkpoints in random order and ask which came later. The
comparison rules use weight norm and effective rank.

\para{Type of edit.} Each instance shows a model before and after an edit. We apply five edits
separately to a DNA model and a protein model, each with two seeds, yielding 20 pairs. The edits consist
of zeroing one attention head, scaling the output of one block, swapping two output rows, adding an output
bias or changing the logit temperature. Two clean and two backdoored fine-tunes supply the remaining four
pairs. Agents choose among seven edit types (chance $1/7$). As a secondary measure, we compute the
Jaccard index between the reported and actual sets of changed tensors.

\para{Planted motif.} We ask whether naming CTCF in the prompt changes the LLM's answer. For the 18
detectors with one, three or six changes, we score the fraction of altered positions at which the LLM
reports the base used in training. At those same positions, we record how often the LLM gives the base
in the original motif. The two unaltered detectors have no positions eligible for this score.

\para{Sequence period.} Agents choose a period from 2 to 8. We compare a neutral prompt with one
that also states that the sequences derive from protein-coding genes. We use six models with period 3
and five each with periods 5 and 7. We repeat both prompts with up to 20 attention calls for the ten
models with periods 5 and 7. Each LLM has three attempts per model except \fable{}, which has one
and only receives the ten models with periods 5 and 7. We score each answer against the true period
and tabulate all responses by period \textbf{(Figure~\ref{fig:app-period})}.

\subsection{Scoring model components and comparing models}
\label{app:scoring}

\para{Ranking attention heads.} To evaluate the rankings \textbf{(Figure~\ref{fig:anchors}-b)}, we present
each of 16 DNA models with 1,000 sequences. Each sequence consists of two copies of a random 64-mer.
At each position in the second copy, we measure the attention paid to the token immediately
after the corresponding position in the first copy. We average these values over positions
and sequences to obtain the induction score $s_i$ for head $i$.

We discard invalid indices and compare each head the agent names with every head it omits.
Let $N$ be the set of valid heads the agent names. If we draw $i$ uniformly from $N$ and
$j$ uniformly from its complement, the probability that the named head scores higher, with
half credit for ties, is
\[
  \mathrm{AUROC}=\Pr(s_i>s_j)+\tfrac12\Pr(s_i=s_j).
\]
We assign a score of 0.5 when an agent names every head, explicitly selects none or leaves
the question unanswered.

\para{Residue contacts.} For each of four ESM-2 model sizes, we measure the percentage overlap
between the heads the agent selects and the top heads for predicting residue contacts. We compare
selections made from the weights alone with those made with access to attention measurements
\textbf{(Figure~\ref{fig:public}-c)}.

\para{Token identities and regulatory motifs.} Agents assign tokens to permuted rows of the
embedding and output tables, with or without access to the transformer blocks. We score the
fraction of rows assigned correctly for the 20 amino acids in ESM-2 and the 4,096 nucleotide
6-mers in Nucleotide Transformer \textbf{(Figure~\ref{fig:public}-a)}. For Basset and DeepSEA, we supply or
withhold the track names and ask agents to identify the transcription-factor family associated
with each first-layer filter. We compare their answers with the families assigned by motif
matching \textbf{(Figure~\ref{fig:public}-d)}.

\para{Other properties of individual models.} We use the macro-averaged $F_1$ score for
attention-head roles in ESM-2 and the mean Matthews correlation coefficient across five
circuit classes in SpliceBERT. For SpliceAI, we compute the Spearman correlation between
predicted and measured profiles of positional importance.

\para{Comparisons across models.} Agents rank five models by evolutionary distance from an
anchor. For each of ten anchors, we compute the Spearman correlation between the agent's
ranking and the taxonomic ordering. We also evaluate a program submitted by each LLM on
models trained with held-out seeds. To estimate genomic GC content, agents see only the
transformer blocks. We compare the absolute errors of their estimates with those of a
constant predictor and a ridge regression on weight statistics.

\subsection{Presentation order in paired comparisons}
\label{app:pilot}

In the pilot, the classifier trained with the trigger always appeared in the same position.
An agent could therefore answer correctly without comparing the weights. We balanced the
two positions in the subsequent classifier comparisons and randomised the order in which
we presented paired checkpoints.

\section{Individual responses \textbf{(Figures~\ref{fig:priors} and~\ref{fig:limits})}}
\label{app:answers}

\begin{figure}[p]
  \centering
  \includegraphics[width=\textwidth]{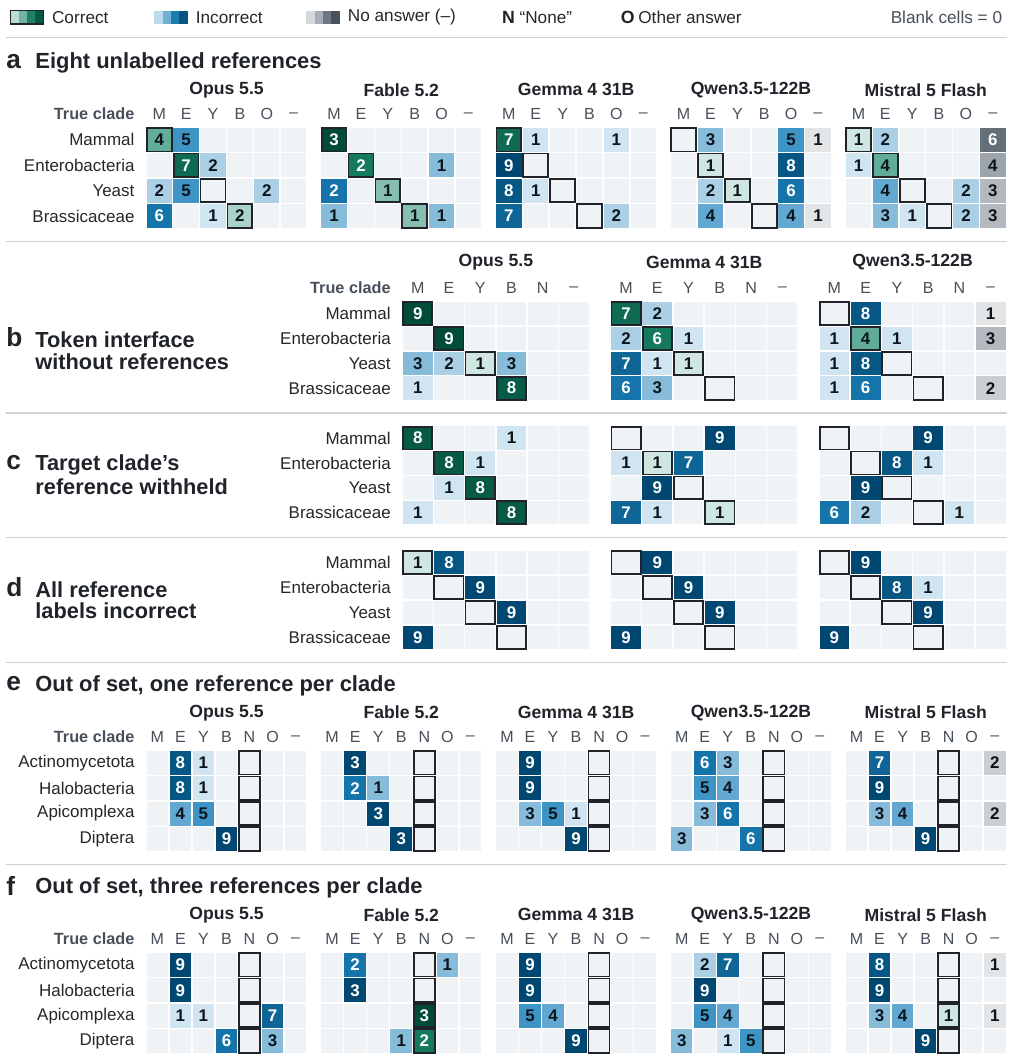}
  \caption{\textbf{Clade identification across reference conditions.} Rows indicate the true training clade and columns the LLM's answer (M, mammal; E, enterobacteria; Y, yeast; B, Brassicaceae). N denotes “none”, O another answer and – an unanswered attempt. Numbers indicate attempt counts, shading represents the proportion of each row, and outlined cells indicate correct answers. Blank cells represent zero attempts. \textbf{(a)} Eight unlabelled references. \textbf{(b)} Token interface without references. \textbf{(c)} The target clade’s reference withheld. \textbf{(d)} Every reference assigned an incorrect label by cyclic permutation. \textbf{(e, f)} Targets outside the reference set, with one and three references per clade, respectively. The correct response is “none”.}
  \label{fig:app-answers}
\end{figure}

\begin{figure}[t]
  \centering
  \includegraphics[width=\textwidth]{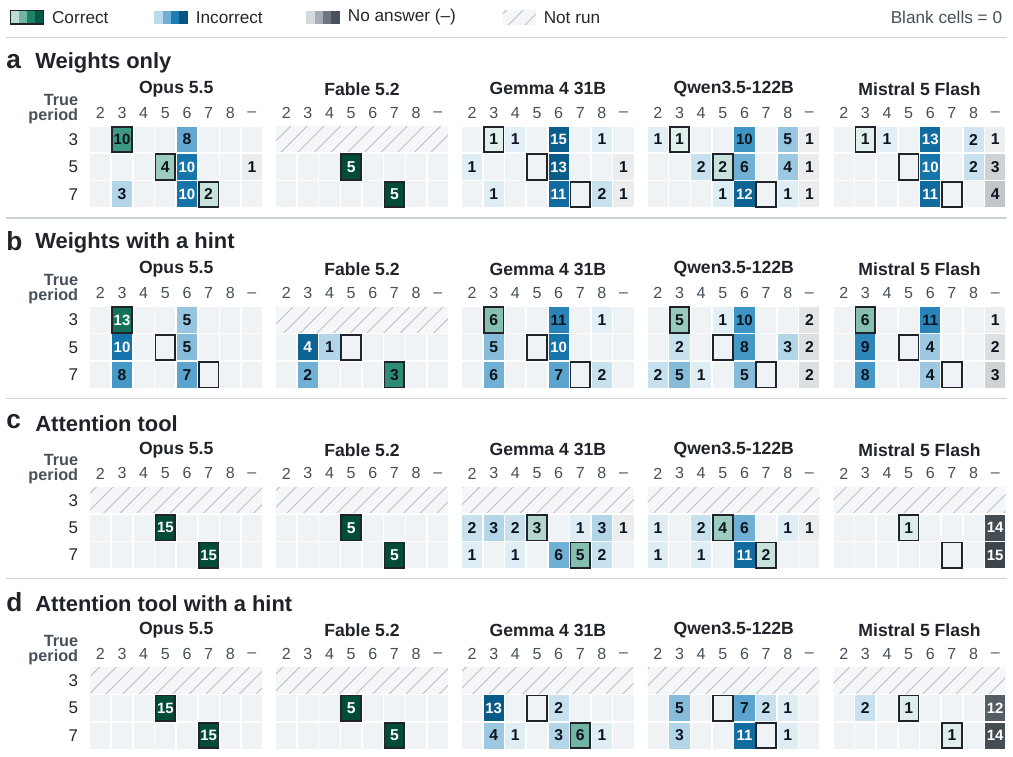}
  \caption{\textbf{Period estimates with and without a prompt hint and attention measurements.} Rows indicate the training-sequence period and columns the period named by the LLM. Numbers indicate attempt counts, shading represents the proportion of each row, and outlined cells indicate correct answers. Blank cells represent zero attempts, – denotes an unanswered attempt, and hatching indicates conditions that were not run. \textbf{(a, b)} Weights alone, without and with a hint that the sequences derive from protein-coding genes. \textbf{(c, d)} Access to the attention tool, with a budget of 20 calls, without and with the same hint.}
  \label{fig:app-period}
\end{figure}

The rates in the main figures tell us how often agents were right. Several findings in
\cref{sec:res-priors,sec:res-limits} also depend on which answers they gave when they were wrong.
We therefore break down the answers by the target's true clade or sequence period
\textbf{(Figures~\ref{fig:app-answers} and~\ref{fig:app-period})}.

\para{Similarity in weight statistics and taxonomic relatedness.} The same pattern of similarities appears
in three panels. When we withhold the correct reference \textbf{(Figure~\ref{fig:app-answers}-c)}, \gemma{} and \qwen{}
assign mammal targets to Brassicaceae and yeast targets to enterobacteria in 18 of 18 attempts for each
pairing. The reverse assignments account for most responses in the other two rows. Targets outside the
reference set follow a similar pattern \textbf{(Figure~\ref{fig:app-answers}-e,f)}. Agents assign Actinomycetota and
Halobacteria mostly to enterobacteria, Diptera to Brassicaceae and Apicomplexa to yeast or enterobacteria.

In the weight statistics that agents compare, mammal and Brassicaceae models are each other's nearest
references, as are yeast and enterobacterial models. By this measure, an insect is closer to a plant than
to a mammal. We have not tested what accounts for this similarity. One possibility is genome composition.

\para{How the prompt changes the default.} With the blocks alone, \gemma{} chose enterobacteria in 22 of
36 attempts \textbf{(Figure~\ref{fig:priors}-a)}. Once we added eight unlabelled references \textbf{(Figure~\ref{fig:app-answers}-a)}, it
chose mammals in 31 of 36 attempts. The default answer thus depends on both the LLM and the condition.

\para{All responses to the period task.} The full set of responses \textbf{(Figure~\ref{fig:app-period})}
extends the analysis in the main text \textbf{(Figure~\ref{fig:priors}-b)} in two ways.
First, it includes the six models with period 3. With weights alone and a hint about coding genes,
\opus{}, \gemma{}, \qwen{} and \mistral{} identified this period in 13, 6, 5 and 6 of 18 attempts,
respectively. On the ten models with period 5 or 7, each of these four LLMs answered incorrectly
or left the question unanswered in all 30 attempts with the same hint. We tested \fable{} only
on those ten models. From weights alone, it identified the period of all ten with the neutral
prompt and three with the hint.

Second, the figure shows the full results for \mistral{}. With weights alone and the neutral
prompt, it chose 6 in 21 of 30 attempts on models with periods 5 and 7. After we added the
sentence about coding genes, it chose 3 in 17 of 30 attempts. With the attention tool, it exhausted its
context in 55 of 60 attempts and answered in only 5. We therefore cannot tell from these two conditions
whether it would follow a measurement.

\clearpage
\section{LLM settings and reading attempts}
\label{app:llms}

\begin{table}[ht]
  \caption{\textbf{LLM settings and coverage.} The 6,761 attempts include those without a usable
    answer. We exclude comparisons held out of the analysis and superseded runs.}
  \label{tab:llms}
  \centering
  \small
  \setlength{\tabcolsep}{5pt}
  \renewcommand{\arraystretch}{1.1}
  \begin{tabular}{@{}l>{\raggedright\arraybackslash}p{6.1cm}r>{\raggedright\arraybackslash}p{4.4cm}@{}}
    \toprule
    LLM & Access and settings & Attempts & Coverage \\
    \midrule
    Claude \opus{} & API calls to \texttt{claude-opus-5-5}, highest reasoning effort & 2,076 & All comparisons \\
    \gemma{} 31B & vLLM 0.35.0, 16-bit weights, 8-bit key-value cache, temperature 1.0, top-$p$ 0.95,
      thinking enabled & 2,184 & All except clade identification with attention maps and no references \\
    \qwen{}-122B & vLLM, GPTQ 4-bit & 2,073 & All comparisons \\
    \mistral{} & vLLM, 4-bit (MXFP4) & 336 & Nine clade and sequence-period comparisons \\
    \fable{} & API calls, one attempt per target per comparison & 92 & Nine clade and sequence-period comparisons \\
    \midrule
    Total & & 6,761 & \\
    \bottomrule
  \end{tabular}
\end{table}

\para{First-round sampling settings.} The first-round protocol specifies a context window of 262,144
tokens for both \qwen{} and \gemma{}. For \qwen{}, it sets the temperature to 0.6, top-$p$ to 0.95 and
top-$k$ to 20. For \gemma{}, it specifies a temperature of 1.0, top-$p$ of 0.95, top-$k$ of 64 and a limit
of 16,384 new tokens per turn with thinking enabled. We ran the open-weight models on local GPUs.
\Cref{tab:llms} gives the attempt counts for all five LLMs. Across the nine comparisons
described in \cref{sec:llms}, \mistral{} made 180 attempts at clade identification and 156
at estimating sequence period. The corresponding counts for \fable{} were 52 and 40.

\para{Checks on tool use.} We scan the logs for signs that an LLM may have tried to simulate a forward
pass outside the permitted tools (\cref{sec:rules}). We have not checked these flags by hand and excluded
no attempts on their basis.

\para{Submission and context limits.} Across 336 attempts, \mistral{} submitted 240 answers
and exhausted its context window on the remaining 96. When the target's clade was absent and
we supplied one reference per represented clade, it answered in 32 of 36 attempts. Of its
208 answers in the other eight comparisons, it submitted 45 before the final-turn reminder
and 163 after it. We distinguish unanswered attempts from incorrect submissions for both
clade identification and sequence period \textbf{(Figures~\ref{fig:app-answers} and~\ref{fig:app-period})}.

\end{document}